\pdfoutput=1
\documentclass[11pt]{article}
\usepackage[preprint]{acl}
\newcommand{\bibfile}{main_arxiv}
\author{Xiang Zhang$^{1,2}$ \quad Chunning Hou$^{1,}$\thanks{Corresponding author.} \quad Yihong Pan$^{3}$ \quad Hang Yu$^{4}$ \\
  {\small $^1$Qinghai Institute of Technology \quad $^2$Qinghai University \quad $^3$Nankai University \quad $^4$Shanghai University} \\
  {\small\texttt{xzhang.algo@gmail.com} \quad \texttt{houchunning@qhit.edu.cn}} \\
  {\small\texttt{yihong.pan@mail.nankai.edu.cn} \quad \texttt{yuhang@shu.edu.cn}}
}

\newcommand{\CortexAcknowledgments}{%
  \section*{Acknowledgments}
  The authors acknowledge financial support from the Kunlun Talent Project of Qinghai Province (2025-QLGKLYCZX-029).
}
\usepackage{times}
\usepackage{latexsym}
\usepackage[T1]{fontenc}
\usepackage[utf8]{inputenc}
\usepackage{microtype}
\usepackage{inconsolata}
\usepackage{graphicx}
\usepackage{booktabs}
\usepackage{amsmath}
\usepackage{amssymb}
\usepackage{mathtools}
\usepackage{algorithm}
\usepackage{algorithmic}
\usepackage{amsthm}
\usepackage{enumitem}
\usepackage{xcolor}
\usepackage{needspace}
\usepackage{bm}
\usepackage{multirow}
\usepackage{makecell}
\usepackage{tabularx}
\usepackage{array}
\usepackage{pifont}

\newcommand{\method}{\textsc{CBM-Cortex}}

\theoremstyle{plain}
\newtheorem{proposition}{Proposition}

\theoremstyle{definition}
\newtheorem{definition}{Definition}
\theoremstyle{remark}

\newcommand{\Mzero}{\mathcal{M}_0}

\AtBeginDocument{\Urlmuskip=0mu\relax}

\makeatletter
\@ifpackageloaded{lineno}{%
  \ifdefined\IfFormatAtLeastTF
  \IfFormatAtLeastTF{2025-06-01}{%
    \IfPackageAtLeastTF{lineno}{2026-02-16}{%
      \IfPackageAtLeastTF{lineno}{2026-02-17}{}{%
        \RemoveFromHook{build/column/before}[lineno]%
        \AddToHook{build/column/after}{%
          \setbox\@outputbox\vbox{%
            \boxmaxdepth\@maxdepth
            \protected@write\@auxout{}{%
              \string\def\string\@LN@column{\if@firstcolumn1\else2\fi}}%
            \box\@outputbox}%
        }%
      }%
    }{}%
  }{}%
  \fi
}{}
\makeatother

\usepackage[capitalize,noabbrev]{cleveref}

\title{From Rules to Concepts and Back:\\Learning Relational Abstractions for Multi-Hop Reasoning}

\begin{document}
\maketitle

\begin{abstract}
A multi-hop reasoner can extract all the facts needed to answer a question and still lack a rule for combining them. Can rules learned for other relations supply the missing step? We introduce CBM-Cortex, a concept bottleneck model that learns new predicates from recurring roles in rules and uses them to propose missing inferences. A frozen language model extracts facts. The learner induces rules from short chains and forms concepts without concept labels. For complete rule families, we prove that factoring through a shared predicate preserves all original relation scores at the least fixed point. For incomplete families, the learner tests proposed extensions on training graphs and rejects those that introduce new false positives under recursive closure. On 495 CLUTRR gold-graph queries involving withheld \emph{mother} combinations, active transfer raises accuracy from 52.32\% to 94.95\%. From 1,815 stories without gold graphs or hand-written inverse rules, CBM-Cortex discovers four kinship concepts and compresses 167 rules to 154. With factoring alone, it achieves 48.74\% accuracy on ten-hop questions, compared with 33.61\% for FOIL and 35.29\% for DeepSeek-R1-Distill-Qwen-32B. Interventions on CLUTRR and GraphLog trace which facts and concepts support a conclusion. On NL-Fortress, disabling the wall-guard concept reverses every initially positive prediction of the 3B system, while changing a distractor reverses none.
\end{abstract}

\section{Introduction}
\label{sec:intro}

\begin{figure}[t]
\centering
\includegraphics[width=0.965\columnwidth]{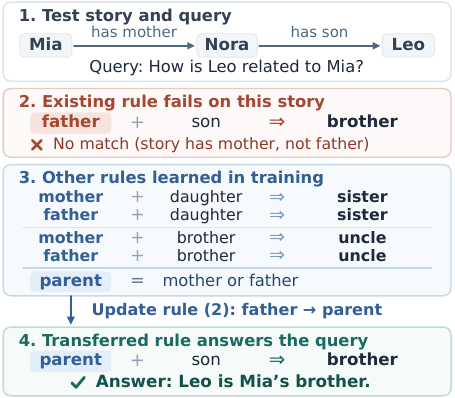}
\caption{The extension is checked during training.}
\label{fig:transfer}
\end{figure}

An error early in a reasoning chain can propagate through later steps \citep{dziri2023faith}. Multi-hop reasoning can also fail when every fact is correct. A learner may know each relation along a path yet lack a rule for composing them. Where can it find evidence for the missing rule?

A language model can generate a chain of thought \citep{wei2022chain} or a program \citep{gao2023pal} for each question, but solving queries in isolation builds no shared rule library across stories. DSR-LM \citep{zhang2023dsrlm} learns reusable rules over a fixed kinship vocabulary on CLUTRR. It can express either path in \Cref{fig:transfer}, but one rule alone gives no reason to propose the other.

Suppose the learner recognizes a brother only through a shared father. Mia and Leo share a mother. The clue comes from rules for \emph{sister} and \emph{uncle}, where \emph{mother} and \emph{father} fill the same role. Factoring those four rules with a shared \emph{parent} saves no rules, yet \emph{parent} suggests extending \emph{brother}. We reject that extension if closure adds a false positive on a labelled training pair.

\begin{figure*}[t]
\centering
\includegraphics[width=\textwidth]{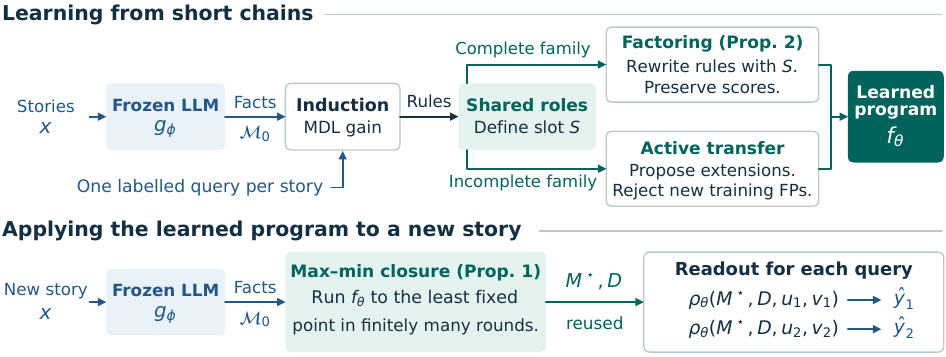}
\caption{The frozen reader never sees the query. Factoring uses only the upper branch. Active can use both branches for the same slot in one program $f_\theta$. It rejects extensions that add false positives (FPs) on labelled training pairs after closure. Queries about the same story share one closure.}
\label{fig:architecture}
\end{figure*}

Making \emph{parent} explicit lets us test whether the answer depends on it. The original concept bottleneck model (CBM) predicts a predefined set of concepts and maps their values to a label \citep{koh2020concept}. In \method{}, the learner discovers concepts from the rules it induces and uses them to factor or extend its recursive program (\Cref{fig:architecture}). We hold \emph{parent} at zero throughout closure because a later rule could otherwise derive it again from the same facts.

\Needspace{5\baselineskip}
\paragraph{Contributions.}
\begin{itemize}[leftmargin=*,topsep=2pt,itemsep=2pt]
  \item \textbf{Rule-driven concept formation and dual use.} The rules that reveal an abstraction need not be the ones it helps complete, even when factoring saves no rules. We prove factoring preserves scores at the least fixed point and check extensions under closure (\Cref{sec:method}).
  \item \textbf{Long-chain and compositional generalization.} On 119 ten-hop CLUTRR questions \citep{sinha2019clutrr}, \method{} answers 58 correctly, versus 42 for DeepSeek-R1-Distill-Qwen-32B and 40 for FOIL. On gold graphs, transfer raises accuracy from 52.32\% to 94.95\% on the \emph{mother} holdout (\Cref{sec:exp_clutrr,sec:scarcity}).
  \item \textbf{Recursive provenance and causal interventions.} On GraphLog \citep{sinha2020evaluating}, \method{} loses target support on 36.1\% of its eligible reference cuts and FOIL on 3.84\% of its own. On NL-Fortress, setting the wall guard to zero flips 100\% of the 150 initially positive 3B predictions on clean scenes. Setting beacon proximity to zero flips 0\% (\Cref{sec:exp_graphlog,sec:exp_fortress}).
\end{itemize}

\Needspace{5\baselineskip}

\section{Related Work}
\label{sec:related}

\paragraph{Reading and deduction.}
PAL executes model-generated code \citep{gao2023pal}, while SatLM, Logic-LM and LINC pass a formalization to a symbolic solver \citep{ye2023satlm,pan2023logiclm,olausson2023linc}. SymBa calls the model when its solver cannot prove a subgoal \citep{lee2025symba}. In \method{}, the reader extracts facts once per story and the program can answer multiple queries from the same closure (\Cref{app:positioning}).

\paragraph{Learning across stories.}
On CLUTRR, Hypotheses-to-Theories guides a language model with rules induced from symbolic examples \citep{zhu2023htt}. Reason Popper-ly learns composition rules from generated traces to check and repair later traces \citep{chen2026popperly}. We induce executable rules from extracted facts and one labelled query per story.

DSR-LM \citep{zhang2023dsrlm} jointly trains the extractor and rule weights under integrity constraints in Scallop \citep{li2023scallop}. We freeze the extractor and learn new predicates.

\paragraph{When does predicate invention enable new inferences?}
FOIL, AMIE+ and AnyBURL induce rules from relational data \citep{quinlan1990foil,galarraga2015amie,meilicke2019anyburl}. ChatRule prompts a language model with graph paths and relation names to generate rules \citep{luo2025chatrule}. Predicate invention can proceed through bottom-up generalization \citep{hocquette2020invention} or hierarchical meta-rules \citep{glanois2022hri}.

Knorf invents predicates to compress logic programs while preserving their unfolded clauses \citep{dumancic2021refactoring}. In \Cref{fig:transfer}, factoring the four rules for \emph{sister} and \emph{uncle} leaves two shared rules and two definitions of \emph{parent}. The program is no shorter, yet the new predicate suggests a rule for \emph{brother}. We test whether such extensions generalize by withholding combinations of relations during training (\Cref{sec:scarcity}).

\paragraph{Interventions under recursion.}
Concept bottlenecks expose intermediate predictions for correction \citep{koh2020concept}, though continuous representations can carry information beyond the concept label \citep{mahinpei2021promises}. Relational CBMs support concept and rule interventions \citep{barbiero2024rcbm}, and Graph CBMs learn dependencies among concepts \citep{xu2026graphcbm}. In CR-CBM \citep{crcbm2026}, each definition refers only to lower levels. In our recursive programs, clamping a concept throughout closure tests whether other derivations can sustain the answer (\Cref{fig:intervention}).

\section{Learning and Reusing Relational Abstractions}
\label{sec:method}

\subsection{What the language model supplies}
\label{sec:carriers}

Given a story $x$ and query $(u,v)$, \method{} computes $\Mzero=g_\phi(x)$ and $(M^\star,D)=f_\theta(\Mzero)$, where $D$ records derivation depths. The readout returns $\hat y=\rho_\theta(M^\star,D,u,v)$. The frozen reader $g_\phi$ extracts facts without seeing $(u,v)$, which enters only at readout. On CLUTRR, $g_\phi$ reads the name list and full story to resolve pronouns, outputting only stated relations and text-derived unary attributes; all multi-hop deduction takes place in $f_\theta$.

A triple $(a,r,b)$ means that $b$ is $a$'s $r$. For \Cref{fig:transfer}, the reader supplies $\mathit{mother}(\text{Mia},\text{Nora})$ and $\mathit{son}(\text{Nora},\text{Leo})$. The measurement structure $\Mzero$ bundles initial relation matrices $M_0[r]\in[0,1]^{P\times P}$ over $P$ node positions, a binary mask $m$ excluding padding, and unary attributes. Token probabilities determine relation support, while text-derived unary attributes such as gender constrain either endpoint through guards thresholded at $1/2$ (\Cref{app:provenance}).

A rule has a head relation $r$, a source expression $E$ and guards $\mathcal B$, written $r\leftarrow E,\mathcal B$. A source names a relation, reverses its arguments, or composes two sources. We read $\mathit{mother}\circ\mathit{son}$ from left to right, following a link to a mother and then to her son. A guard can require distinct endpoints or test an attribute. A program may negate a relation whose evaluation is already complete.

\subsection{Evaluating a recursive program}
\label{sec:fixpoint}

A recursive rule can use its own conclusions. We compute the least fixed point to retain all consequences of the observations without allowing a cycle to supply its own evidence.

\begin{definition}[Stratification]
\label{def:stratified}
A program partitions its symbols into strata $\mathcal S_0,\ldots,\mathcal S_L$. The base stratum contains immutable attributes and relations without defining rules. For a head in $\mathcal S_s$, $s>0$, sources and positive guards refer to strata at most $s$, and negated guards refer to strictly lower strata. Non-monotone counts are excluded from recursion. A symbol with both observations and rules belongs to its defining stratum and starts at $M^{(0)}[r]=M_0[r]$; other derived relations start at 0.
\end{definition}

We evaluate strata in order, where $M^{(0)}$ initializes the current stratum and $M^\star$ is its closed state. Each round reads the prior round's matrices, using G\"odel conjunction and disjunction \citep{hajek1998metamathematics} for positive inference and standard complement $1-v$ for frozen negations: the weaker link limits a witness and the strongest witness sets a composition's support. For active $a,c$,
\begin{align}
\mu_{E_1\circ E_2}(a,c)
 &=\max_{b:m_b=1}\min\{\mu_{E_1}(a,b),\mu_{E_2}(b,c)\}.
\label{eq:godel_prod}
\end{align}
Here $\mu$ evaluates in $M$; direct references read $M[r]$ and converses transpose their operand. Writing $\mathcal R[r]$ for the rules of $r$ and omitting $(a,c)$,
\begin{align}
F_s(M)[r](a,c)&=\max_{(E,\mathcal B)\in\mathcal R[r]}
    \min\{\mu_E,\mu_{\mathcal B}\},
\label{eq:godel_step}
\end{align}
where $\mu_{\mathcal B}$ is the minimum guard degree. An empty guard set contributes 1, an empty maximum 0, and inactive endpoints receive 0. We retain previous consequences by iterating $T_s(M)=\max\{M,F_s(M)\}$ from $M^{(0)}$; the next proposition characterizes this closure.

\begin{proposition}[Finite closure and support along a chain]
\label{prop:fixpoint}
Let $\mathcal V_s$ contain the finitely many initial and frozen input degrees, their required complements, and $0,1$. Iterating $T_s$ from $M^{(0)}$ reaches the least fixed point of
$G_s(M)=\max\{M^{(0)},F_s(M)\}$
within $|\mathcal S_s|P^2(|\mathcal V_s|-1)+1$ rounds.

A valid derivation with leaf degrees $\alpha_i$ and guard degrees $\gamma_j$ supports its conclusion to degree at least
$\min\{\min_i\alpha_i,\min_j\gamma_j\}$.
Thresholding at $1/2$ commutes with the update if no value entering a negation equals $1/2$.
\end{proposition}

The round bound applies to relation values (\Cref{app:proofs}). Along an unguarded ten-hop path, ten links of degree 0.9 yield support 0.9 under minimum and 0.35 under multiplication. A missing link still breaks the path. This distinction lets us isolate numerical attenuation from extraction errors.

\paragraph{Complete reducibility under recursion.}
On a fixed finite input we can unroll a stratum up to convergence. Every rule application reads an earlier round or a completed lower stratum, so tracing dependencies backwards terminates at observations, declared primitives and constants. An individual derivation explains how a conclusion was obtained; determining whether a particular fact was \emph{necessary} requires checking alternative derivations.

\subsection{Learning rules from short chains}
\label{sec:learning}

Each training graph supplies one labelled query $(u_q,v_q,y_q)$, where the observed answer is positive and other target labels on that pair are negatives. On gold CLUTRR graphs, we also mark self-relations and mutually exclusive alternatives to observed edges as negatives; text and GraphLog use query-pair supervision alone, leaving other pairs unlabelled.

On two-hop stories we enumerate direct and two-link sources, allowing converses inside compositions when text states relations in either direction. Motivated by minimum description length (MDL) \citep{rissanen1978modeling}, the learner greedily adds rules scoring
\begin{align}
\Delta G(f)={}&\mathrm{TP}_{\rm new}-w_{\rm fp}\mathrm{FP}_{\rm new}
 \nonumber\\
 &-(\lambda_{\rm form}+\lambda_{\rm lit}|\mathcal B|),
\label{eq:mdl_gain}
\end{align}
where $\mathrm{TP}_{\rm new}$ and $\mathrm{FP}_{\rm new}$ count labelled positives and negatives newly covered by $f$ at the $1/2$ threshold relative to already selected rules. We require positive gain, minimum marginal support, and minimum marginal precision $\mathrm{TP}_{\rm new}/(\mathrm{TP}_{\rm new}+\mathrm{FP}_{\rm new})$. We then run these rules to closure on all training stories. For uncovered queries, a second round enumerates binary compositions over the expanded vocabulary of base relations and first-round heads, allowing three-hop deductions with a quadratic number of source pairs. An optional filter rejects rules whose predictions disagree too often with observed non-query edges (\Cref{alg:graph_cortex}).

\subsection{Discovering and reusing concepts}
\label{sec:slots}

For each relation $a$, define its set of rule contexts
\begin{align}
\mathcal C(a)
 ={}&\{(t,\mathrm L,c,\mathcal B):(a\circ c,\mathcal B)\in\mathcal R[t]\}
 \nonumber\\
 &\cup\{(t,\mathrm R,c,\mathcal B):(c\circ a,\mathcal B)\in\mathcal R[t]\},
\label{eq:shared_ctx}
\end{align}
so $s(a,b)=|\mathcal C(a)\cap\mathcal C(b)|$ counts contexts where $a$ and $b$ fill the same role. When relations in $A$ recur in matching contexts, a fresh zero-initialized \emph{slot} $S$ with rules $\{S\leftarrow a:a\in A\}$ gives $M^\star[S]=\max_{a\in A}M^\star[a]$ at closure. We call the slot for $\mathit{mother}$ and $\mathit{father}$ \emph{parent}. The score for Nora as Mia's parent is the maximum of the corresponding \emph{mother} and \emph{father} scores.

\paragraph{Factoring complete contexts.}
Replacing $\kappa$ disjoint complete groups of $|A|$ rules with $\kappa$ shared rules and $|A|$ definitions saves $\kappa(|A|-1)-|A|$ rules before deduplication; the next proposition shows when this rewrite preserves all original relations.

\begin{proposition}[Preservation under factoring]
\label{prop:slot_equiv}
Introduce a fresh, zero-initialized $S\in\mathcal S_s$ with exactly the definitions $S\leftarrow a$ for $a\in A\subseteq\bigcup_{j\leq s}\mathcal S_j$. Replace each disjoint complete group
$\{t\leftarrow a\circ c,\mathcal B:a\in A\}$
with $t\leftarrow S\circ c,\mathcal B$, where $t\in\mathcal S_s$, or perform the symmetric right-hand rewrite. If stratification is preserved, all original relation matrices at the least fixed point are unchanged.
\end{proposition}

The proof uses distributivity of minimum over maximum (\Cref{app:proofs}). Factoring preserves degrees and candidate sets, though an added intermediate step can still affect a depth-based tie-break.

\paragraph{Transferring to an incomplete context.}
In \Cref{fig:transfer}, replacing $\mathit{father}$ with $S$ in $\mathit{brother}\leftarrow\mathit{father}\circ\mathit{son}$ keeps the guard requiring distinct endpoints and permits a new inference through $\mathit{mother}$. Active transfer considers pairs with $s(a,b)\ge 2$ and tests one substitution at a time. A pair with two disjoint shared contexts thus qualifies for transfer even when the two definitions of $S$ offset the savings from factoring.

We reject a proposed branch if it directly covers a supervised negative. If the branch raises a score from below $1/2$ to at least $1/2$ on any pair, even an unlabelled one, we recompute closure on the affected training graphs. We discard the extension if it introduces a false positive for any target relation on a supervised pair (\Cref{sec:scarcity}).

\subsection{Answers and interventions}
\label{sec:causal_protocol}

\begin{figure}[t]
\centering
\includegraphics[width=\columnwidth]{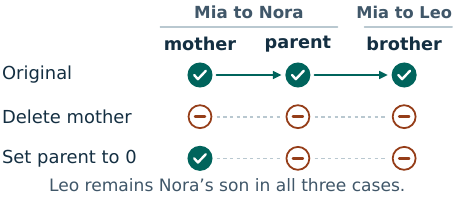}
\caption{Two interventions on the example in \Cref{fig:transfer}. Each breaks the only proof that Leo is Mia's brother. Clamping the entire \emph{parent} relation to zero leaves the \emph{mother} edge available to other rules.}
\label{fig:intervention}
\end{figure}

For a query $(u,v)$, the candidate set contains each target relation with $M^\star[r](u,v)\geq 1/2$. The model abstains if the set is empty, returns the sole candidate if unique, and resolves conflicts by higher degree, lower recorded derivation depth, higher training precision and lexical order (GraphLog omits training precision for both systems; \Cref{app:grid_selfcontained}).

A conclusion may depend on a fact, on the concept through which the program uses it, or on both (\Cref{fig:intervention}). For an \emph{edge edit} ($\mathrm{do}_{\rm obs}$), we delete an observation and recompute closure. Independent reference rules classify each deletion as a cut or non-cut. We evaluate edits on queries initially answered correctly by both systems on CLUTRR and jointly supported by both systems on GraphLog. For a \emph{concept intervention} ($\mathrm{do}_{\rm clamp}$), we hold a slot at zero throughout closure, removing every use of the concept while leaving its defining observations available to other rules. The grid domain replaces relation composition with spatial primitives under the same separation (\Cref{app:grid_selfcontained}).

\section{Experiments}
\label{sec:experiments}

We evaluate CLUTRR first from text and then from gold graphs. GraphLog tests alternative proofs and NL-Fortress tests changes in wording. We withhold proof traces and reference rules from all learners. The fixed-rule DSR-LM baseline uses a published program of 92 rules.

\subsection{Reasoning from CLUTRR stories}
\label{sec:exp_clutrr}

CLUTRR \citep{sinha2019clutrr} asks for the relation between two people in a story. We train on questions requiring two or three hops. Of 1,146 test queries, 1,003 require four to ten hops and 119 require ten. We call the former set out of distribution (OOD).

\begin{table*}[t]
\centering
\small
\setlength{\tabcolsep}{3pt}
\begin{tabular*}{\textwidth}{@{\extracolsep{\fill}}lrrrrrrr@{}}
\toprule
 & & \multicolumn{3}{c}{Accuracy} & \multicolumn{3}{c}{Before tie-breaking, all queries}\\
\cmidrule(lr){3-5}\cmidrule(l){6-8}
Method & Train & All & 4--10 hops & 10 hops & Unique & Conflict & Abstain\\
\midrule
Qwen2.5-32B, chain of thought & 0 & 50.17 & 49.35 & 33.61 & --- & --- & ---\\
DeepSeek-R1-Distill-Qwen-32B & 0 & 59.42 & 59.22 & 35.29 & --- & --- & ---\\
\midrule
DSR-LM, 92 fixed rules & 1,815 & 46.95 & 44.17 & 34.45 & --- & --- & ---\\
DSR-LM, joint, 150 candidates & 1,815 & 20.16 & 16.45 & 21.01 & --- & --- & ---\\
DSR-LM, joint, 500 candidates & 1,815 & 20.24 & 16.45 & 14.29 & --- & --- & ---\\
\midrule
AMIE+ (standard confidence) & 1,815 & 52.36 & 49.85 & 33.61 & 1.22 & 79.76 & 18.59\\
FOIL & 1,815 & 55.15 & 52.14 & 33.61 & 3.32 & 78.01 & 18.41\\
\method{} & 1,815 & 62.13 & \textbf{61.12} & \textbf{48.74} & 34.21 & 39.27 & 24.08\\
\method{} with edge filter & 1,815 & \textbf{62.65} & \textbf{61.12} & 47.06 & \textbf{42.32} & 29.14 & 25.92\\
\bottomrule
\end{tabular*}
\caption{CLUTRR from text (1,146 test queries, \%). \emph{Train} counts task-specific training stories (0 for prompted models). DSR-LM rows report our adaptation of \citet{zhang2023dsrlm} with fine-tuned RoBERTa, 2,020-story dev selection and continuous argmax scoring (9,074-story runs and ablations in \Cref{tab:dsr_text}). The bottom four rows share frozen 32B extractions; Unique counts single \emph{correct} candidates (excluding incorrect singletons), Conflict counts multiple candidates.}
\label{tab:clutrr_slm}
\end{table*}

\paragraph{What can be learned from text alone?}
We sample 1,815 of the 9,074 training stories, stratified by hop count. Frozen Qwen2.5-32B-Instruct \citep{qwen2024qwen25} extracts the facts. The learner receives query labels but no gold graphs, dataset-provided gender metadata or hand-written inverse rules. It can reverse either link in a composition. For example, \emph{Nora took her daughter Mia to school} gives an edge from Nora to Mia, but a query may start at Mia. Disabling converses lowers overall accuracy from 62.13\% to 19.02\%.

The learner uses all four available slots. It groups \emph{daughter} with \emph{son}, \emph{brother} with \emph{sister}, \emph{father} with \emph{mother}, and \emph{husband} with \emph{wife}. Factoring these groups reduces 167 rules to 154, including eight rules defining the slots. Of the 154 rules, 106 use a converse. This run uses factoring alone.

\begin{figure*}[t]
\centering
\includegraphics[width=0.88\textwidth]{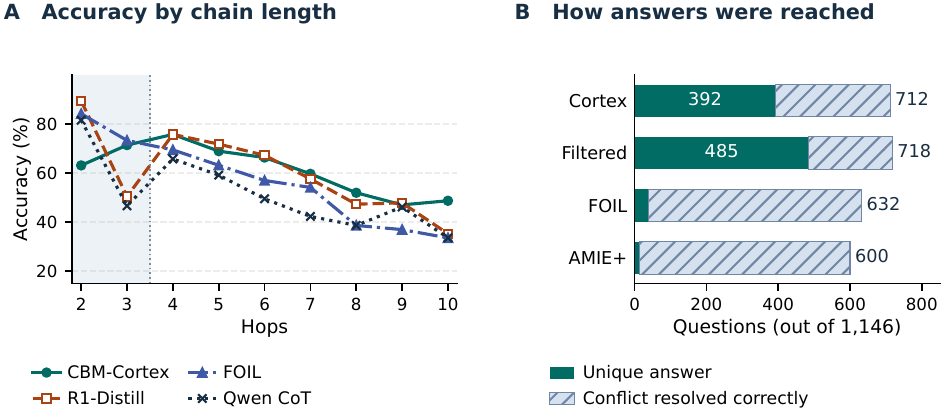}
\caption{CLUTRR from raw stories (shaded: training lengths). Bars split correct answers into unique-candidate vs.\ tie-broken predictions; Filtered adds the observed-edge filter.}
\label{fig:clutrr_decay}
\end{figure*}

\paragraph{How often do the rules settle the answer?}
With the same 32B extractions, converse access and tie-breaker (\Cref{tab:clutrr_slm}), FOIL returns a single candidate on 41 queries and \method{} on 420, with similar precision (38/41 and 392/420). \method{} resolves 320 of 450 conflicts correctly, for 712 correct answers. Adding the observed-edge filter raises uniquely correct answers from 392 to 485 and abstentions from 276 to 297, for a net gain of six correct answers (\Cref{fig:clutrr_decay}).

\paragraph{How does the comparison change with length?}
At four hops, \method{} and DeepSeek-R1-Distill-Qwen-32B \citep{deepseek2025r1} both score 75.79\%. At ten hops, they answer 58 and 42 of 119 queries correctly. R1 reaches the 4,096-token cap on 43 queries (42/76 on completions), and \method{} abstains on 46; we evaluate all 119. Across all 1,146 stories, estimated language-model costs average 18.36 and 100.74 TFLOPs per story with prefix caching (59.97 and 117.18 uncached; \Cref{tab:compute_full}). Rule induction runs once.

\paragraph{Separating extraction from induction.}
Fitting rules on 7B extractions reaches 38.05\% overall (35.69\% OOD), versus 29.58\% for 7B chain of thought. Holding one gold-trained program fixed with 26 one-hop converses and swapping only the extractor moves accuracy from 23.47\% (3B) to 43.37\% (7B) and 65.01\% (32B; \Cref{tab:grounding}).

\paragraph{Do short chains predict success on longer ones?}
On four- to ten-hop questions, \method{} reaches 61.12\% with the 32B reader. We train DSR-LM on the same 1,815 stories and select checkpoints on 2,020 short development stories. Our adaptation reaches 44.17\% with 92 fixed rules and 16.45\% in both joint configurations (\Cref{tab:clutrr_slm}). With the 7B reader, \method{} scores 35.69\%, between the fixed and jointly learned models.

With all 9,074 training stories, the joint model with 500 candidates answers 130 of 143 short questions correctly (90.91\%) and the fixed-rule model answers 129 (90.21\%). On longer chains, the fixed-rule model leads by 23.83 percentage points (47.36\% versus 23.53\%). Short-chain accuracy alone gives little indication of this difference in generalization (\Cref{tab:dsr_text}).

\subsection{What does reusing a concept buy?}
\label{sec:scarcity}

\begin{table*}[t]
\centering
\small
\setlength{\tabcolsep}{2pt}
\begin{tabular*}{\textwidth}{@{\extracolsep{\fill}}lrrrrrrrr@{}}
\toprule
Split & Test $n$ & Edge Trans. & R5 & AMIE+ & FOIL & DSR w/o LM & Flat & Active\\
\midrule
\emph{mother} & 495 & 33.01 & 56.48 & 16.97 & 16.97 & 41.41 & 52.32 & \textbf{94.95}\\
\emph{sister} & 787 & 51.64 & 84.47 & 28.97 & 28.97 & 61.88 & \textbf{99.75} & \textbf{99.75}\\
\emph{son} & 581 & 52.39 & \textbf{81.82} & 71.94 & 71.94 & 80.72 & 71.94 & 77.80\\
\midrule
2\% & 1,003 & $13.78\pm1.6$ & $42.91\pm8.6$ & $7.24\pm2.1$ & $9.77\pm2.6$ & $\mathbf{76.91}\pm6.6$ & $42.39\pm14.8$ & $62.47\pm14.5$\\
5\% & 1,003 & $13.80\pm1.9$ & $86.68\pm4.2$ & $45.02\pm12.4$ & $69.05\pm13.9$ & $75.97\pm5.2$ & $98.29\pm1.6$ & $\mathbf{98.54}\pm1.6$\\
\bottomrule
\end{tabular*}
\caption{Gold-graph generalization on CLUTRR (\%). Top three rows: targeted OOD accuracy on held-out relation pairs (All OOD in \Cref{tab:holdout_full}). Bottom two: All OOD mean $\pm$ sample SD over five subsamples. \emph{DSR w/o LM} is our adaptation of \citet{zhang2023dsrlm} without its language model (filtered dev subsets on holdouts, 2,020 dev graphs on 2\%/5\%; \Cref{app:clutrr_full}). Flat uses no slots; Active learns slots and tests transfers.}
\label{tab:slot_gen}
\end{table*}

With all 9,074 gold training graphs, \method{} compresses 62 rules to 42 while preserving the scores of all original relations. It ties FOIL and AMIE+ at 99.80\% accuracy on long queries and 100\% at ten hops. R5 and our adaptation of DSR without LM reach 93.36\% and 87.84\% on long queries (\Cref{tab:clutrr_main}). To test when a shared concept changes an answer, we withhold particular combinations of relations.

For \emph{mother}, we exclude every training graph that contains a mother edge together with any of five specified partner relations or a second mother edge. The edges need not be adjacent. This leaves 7,225 training graphs and defines a test subset of 495 long queries. We apply the same procedure to \emph{sister} and \emph{son} (\Cref{tab:holdout_full}).

Flat and factoring alone produce identical candidate sets and predictions on all 495 \emph{mother} queries. The two contexts shared by \emph{father} and \emph{mother} yield no net rule savings, so factoring omits the \emph{parent} slot. Active introduces \emph{parent} and tests each substitution separately. In one rule, it accepts the slot in the first position. Using the slot in both positions would cover 31 training negatives, so the second substitution fails the first check. Through three \emph{parent}-slot and two \emph{child}-slot extensions, Active preserves all 259 correct predictions and correctly answers 211 of the 236 queries on which Flat abstained, raising accuracy from 52.32\% to 94.95\% (76.07\% to 97.11\% on all long queries).

On \emph{sister}, the flat program already answers 785 of 787 questions correctly and transfer leaves accuracy unchanged. On \emph{son}, accuracy rises from 71.94\% to 77.80\%, behind R5 (81.82\%) and DSR without LM (80.72\%; \Cref{tab:slot_gen}).

Across six text-based settings (7B and 32B, three holdouts each), Active retains every correct candidate found by Flat and adds the correct label on three more queries. Accuracy falls by 0.25--1.41 percentage points. In 136 of 139 prediction changes, only the recorded depths differ among the readout inputs (\Cref{app:clutrr_full}).

\paragraph{Can the rules derive an answer?}
On the gold-graph \emph{mother} holdout, DSR without LM correctly answers 202 of the 206 queries with positive support. All candidates score zero on the remaining 289; even running its top-100 positive-weight rules to Boolean closure leaves 286 unreachable. Three all-zero ties resolve to the correct label, giving 205 of 495 (41.41\%). Rule coverage drives these errors.

\paragraph{How much does transfer help with fewer examples?}
With 181 graphs, transfer raises mean accuracy on long queries from 42.39\% to 62.47\%, below the 76.91\% of DSR without LM (which selects checkpoints on 2,020 development graphs, whereas \method{} uses no development set). With 453 graphs, Flat already reaches 98.29\% and transfer adds only 13 correct answers across five runs (\Cref{tab:slot_gen}).

\paragraph{Which intermediate steps matter?}
When six target relations appear only in three-hop training questions, the first round alone scores 0\% on the affected OOD queries. Composing its inferred relations in the second round gives 98.81\% without slots (\Cref{tab:r2_non2hop}). Separately, we test graded evidence on fixed extractions. For 7B relation-token scores at ten hops, the fraction of positive maximum degrees below 0.5 falls from 14.3\% with products to 3.2\% with minima, yet both give 33.61\% accuracy (\Cref{tab:godel_vs_prod}). Preserving support and choosing the correct relation are distinct outcomes.

\paragraph{Interventions on gold graphs.}
The full-data program agrees with the independent CLUTRR rules on all 5,809 cut and 1,299 non-cut edits. We align each slot to a reference relation group by validation pair overlap. Among initially correct predictions, suppressing a slot removes support for the answer in 63.63--84.21\% of cases where the group occurs on a non-query pair. Across 1,267 slot--story controls without one, no answer loses support (\Cref{tab:clutrr_audits}).

\subsection{Multiple paths in GraphLog}
\label{sec:exp_graphlog}

\begin{table}[t]
\centering
\small
\setlength{\tabcolsep}{2pt}
\begin{tabular*}{\columnwidth}{@{\extracolsep{\fill}}lrrr@{}}
\toprule
Method & Accuracy & Cut & Keep\\
\midrule
Reference rules & 65.14 & 100.0 & 100.0\\
AMIE+ (PCA) & 0.99 & --- & ---\\
AMIE+ (Std.) & 50.89 & 3.60 & 100.0\\
FOIL & 56.18 & 3.84 & 100.0\\
R5 & 41.79 & --- & ---\\
NCRL & 55.25 & --- & ---\\
R-GCN & 62.07 & --- & ---\\
Edge Transformer & \textbf{73.29} & --- & ---\\
\midrule
\method{} & 59.22 & 36.1 & 99.8\\
\quad Control & 57.63 & 26.7 & 99.8\\
\quad Control + filter & 60.72 & 29.8 & 99.8\\
\bottomrule
\end{tabular*}
\caption{GraphLog (\%). Accuracy matches the retained label. Cut and Keep measure agreement on deletions that remove or preserve reference support, each method on its own jointly entailed cases. Means over five worlds and five runs (short-chain splits for symbolic learners; training seeds on split 42 for neural baselines).}
\label{tab:graphlog_main}
\end{table}

GraphLog v1.1 worlds contain cycles, inverse pairs and alternative paths; although a query may support several relations, the dataset records one. In each of five worlds, we train on 2--3 hops and test on 4--5 hops (7,426 queries).

Edge Transformer best predicts the recorded label (73.29\%), above the reference rules' single-answer score (65.14\%). For factual necessity, we sample up to 50 jointly entailed long graphs per world and split and delete an edge with its inverse (at most one cut and one non-cut each). On reference cuts, \method{} and FOIL lose target support in 36.1\% and 3.84\% of cases; on non-cuts, they retain it in 99.8\% and 100\% (\Cref{tab:graphlog_main}).

Before tie-breaking, the primary program recalls 91.85\% of recorded targets with 58.48\% set $F_1$. Against a matched \emph{Control} fit (minimum support 2, rule cost 1.5; primary uses 3 and 2.0), observed-edge filtering cuts mean rules from 53.5 to 38.5 and lifts label accuracy by 3.09 points, while recorded-target recall drops from 94.61\% to 81.79\% (\Cref{tab:graphlog_perworld}; single-answer reference hit rates and partial AMIE+~(PCA) edits in \Cref{app:h2_diag}).

\subsection{Spatial descriptions in NL-Fortress}
\label{sec:exp_fortress}

\begin{table}[t]
\centering
\small
\setlength{\tabcolsep}{2pt}
\begin{tabular*}{\columnwidth}{@{\extracolsep{\fill}}lrr@{}}
\toprule
Method & Clean & Colloquial\\
\midrule
Qwen2.5-32B & 66.67 & 63.67\\
Qwen2.5-32B + PAL & 49.00 & 63.33\\
R1-Distill-Qwen-32B & 83.33 & 84.67\\
Primitive controls & 100.00 & 100.00\\
\method{} (3B) & 100.00 & 100.00\\
\method{} (7B) & 100.00 & 97.67\\
\bottomrule
\end{tabular*}
\caption{NL-Fortress accuracy (\%) on 300 scenes per condition. The last two rows use the same learned program. The primitive controls have direct access to enclosure and contact. Full results are in \Cref{tab:fortress_full}.}
\label{tab:fortress_main}
\end{table}

NL-Fortress varies the wording while holding a spatial grid fixed. Shuffled English sentences describe a $12\times12$ grid where a fortress is secure if and only if its beacon is enclosed and a watchtower touches a wall. We withhold the enclosure label and train on 400 scenes ($4{\times}4$--$6{\times}6$ rings). Each of 300 OOD scenes ($7{\times}7$--$9{\times}9$ rings) has a clean description and a colloquial version with synonyms and chatter.

With the 7B extractor, 261 of 300 colloquial descriptions yield an exact grid and 293 yield a correct decision, so at least 32 of 39 imperfect grids still give the right answer. The 3B system scores 100\% under both wordings, matching primitive controls (logistic regression and a decision tree on enclosure and contact; \Cref{tab:fortress_main}).

On the 150 initially positive clean scenes, disabling the wall guard flips every 3B prediction while setting beacon proximity to zero flips none; the primitive controls show the same pattern. Five of seven neural CBMs have mean distractor flip rates of 48.0\%--100.0\%, whereas the other two (Hybrid-CBM and CBM-Joint with two latent units) flip on only 1.3\% and 10.4\% of positive predictions under the guard edit (\Cref{tab:fortress_full}).

\section{Discussion}
\label{sec:discussion}

On the gold-graph \emph{mother} holdout, factoring would replace four rules with two shared rules and two definitions. Requiring a shorter program would therefore discard \emph{parent} before the learner could use it elsewhere.

Factoring preserves relation scores (\Cref{prop:slot_equiv}), but the readout also uses derivation depth. Changes in depth alone altered 108 predictions across 3,726 comparisons on text-derived graphs. In the 32B \emph{mother} text holdout, one eight-hop query gave equal support to \emph{niece}, \emph{aunt} and \emph{sister}. Factoring changed their recorded depths from $(7,8,12)$ to $(10,8,13)$, switching the answer from \emph{niece} to \emph{aunt}. The original program could already derive the correct answer. Across the six text holdouts, expanded coverage gave Active three correct answers that Flat could not derive. Among the other 136 predictions that changed under Active, differences in depth corrected 20 errors but introduced 57 (\Cref{app:clutrr_full}).

With the program learned from 32B extractions held fixed, graded inputs yield six more correct answers than thresholded inputs on CLUTRR. The candidate sets stay the same (\Cref{prop:fixpoint}). Applying the edge filter during induction adds another six correct answers, with 116 fewer conflicts and 21 more abstentions.

On GraphLog, a conclusion can survive the loss of one proof. When deleting an edge eliminates every reference proof, tracing a surviving derivation in the learned program can reveal where its rules diverge from the reference.

Decoupling extraction from deduction also localizes errors across domains. On NL-Fortress, 3B and 7B readers share one learned program, so all seven colloquial 7B errors trace to grid extraction rather than the rules, while neural CBMs flip on distractors or rarely flip on guard edits. On CLUTRR, swapping only the frozen reader under fixed rules moves accuracy from 23.47\% (3B) to 65.01\% (32B).

\section{Conclusion}
\label{sec:conclusion}

Concept abstraction in rule-based reasoning does more than compress rules or expose predefined labels. Predicates induced from shared roles can transfer structure across rule families even when they save no rules. The same explicit predicate that enables a new inference also provides a precise point of intervention: we can disable it and test which conclusions still follow from the same facts. Multi-level hierarchies and non-monotone revision remain future work.

\section*{Limitations}
\label{sec:limitations}

\paragraph{Domains and frozen extraction.}
CLUTRR and NL-Fortress use controlled narratives and fixed relation vocabularies that simplify entity and relation extraction. Because the frozen reader extracts facts without seeing the query, we can inspect the triples it reports but cannot observe how it inferred them; if it misses a needed fact, the symbolic program cannot revisit the text. On GraphLog, recording a single answer per query when multiple relations hold can also penalize valid alternative inferences during rule induction.

\paragraph{Expressivity and scale.}
Each learned slot represents a disjunction of base relations rather than a conjunction, and active transfer evaluates pairwise role matches under a fixed slot budget. Transfer checks detect false positives only on supervised pairs, and relations sharing roles in observed rules need not generalize identically in every new context. Our evaluated graphs have at most 44 nodes, where dense binary composition costs $O(P^3)$ per round; scaling to larger knowledge graphs will require sparse retrieval or hierarchical abstraction. Fixed-point guarantees also rely on monotone recursion within each stratum, and closure scores measure rule support rather than calibrated probabilities.

\paragraph{Intervention and readout boundaries.}
In graphs with alternative proofs, clamping a concept or deleting an edge need not flip the prediction if another derivation survives. Furthermore, while factoring preserves all relation scores at the least fixed point (\Cref{prop:slot_equiv}), an added concept step can alter recorded derivation depths and thereby affect depth-based tie-breaks (\Cref{sec:discussion}).

\ifdefined\CortexAcknowledgments
  \CortexAcknowledgments
\fi
\bibliography{\bibfile}

\clearpage
\appendix
\crefalias{section}{appendix}
\section{What transfers between problems?}
\label{app:positioning}

\begin{table*}[!htbp]
\centering\small
\renewcommand{\arraystretch}{1.14}
\begin{tabularx}{\textwidth}{@{}p{.23\textwidth}XX@{}}
\toprule
Approach & Reusable knowledge & Work on a new problem\\
\midrule
PAL and LINC \citep{gao2023pal,olausson2023linc} & A pretrained model, a formal language and an executor. & The model writes a program or translates the premises and conclusion for a prover.\\
SymBa \citep{lee2025symba} & A symbolic procedure for backward chaining. & The solver requests new information from the language model as subgoals arise.\\
Hypotheses-to-Theories \citep{zhu2023htt} & A library of rules retained after testing them on examples. & The language model uses the library to derive an answer.\\
Reason Popper-ly \citep{chen2026popperly} & A composition table learned from training traces. & The table checks individual steps and guides repairs to the generated trace.\\
DSR-LM \citep{zhang2023dsrlm} & A trained relation extractor and weighted logic program. & The program evaluates the evidence supplied by the extractor.\\
\method{} & A recursive program with explicit definitions for auxiliary relations. & Extracted facts seed a closure. All queries about the same graph can use that closure.\\
\bottomrule
\end{tabularx}
\caption{How different systems use rules when a new story arrives. Reusing a rule library can mean consulting it, checking predicted steps against it, or directly executing its rules.}
\label{tab:positioning}
\end{table*}

\paragraph{Learning from relations.}
To isolate the contribution of rule learning, we supply several learners with the same extracted graphs. Our implementations of FOIL and AMIE+ use our relation vocabulary, rule evaluator and tie-breaking procedure. For example, the comparison in \Cref{tab:clutrr_slm} lets all three learners reverse the arguments of a relation inside a composition. Other approaches to induction include constraining the hypothesis space after failed tests \citep{cropper2021popper} and learning differentiable logic programs from noisy examples \citep{evans2018learning}.

\paragraph{Composing evidence along paths.}
R-GCN uses relation-specific messages \citep{schlichtkrull2018modeling}. Edge Transformers update pairs through intermediate entities \citep{bergen2021systematic}. Neural LP learns compositions of relation operators \citep{yang2017differentiable}, while neural theorem provers relax unification and can learn which rules to consider \citep{rocktaschel2017end,minervini2020learning}. R5 and NCRL learn to reduce sequences of relations \citep{lu2022r5,cheng2023neural}. Our implementations select a shortest path between the query endpoints. In a graph with several paths, the alternatives left after deleting one fact are precisely what the edge audit tests.

\paragraph{Concepts and spatial language.}
Concept embeddings represent more than a single scalar per concept \citep{zarlenga2022concept}. DCR uses them to construct logical rules \citep{barbiero2023interpretable}, while post-hoc bottlenecks introduce a concept interface to a trained network \citep{yuksekgonul2023posthoc}. For our intervention tests we use spatial descriptions. StepGame \citep{shi2022stepgame} asks about spatial relations in text. NL-Fortress asks whether a scene satisfies two spatial conditions. Because the grid vocabulary already supplies contact and enclosure, we give the same primitives to a logistic regression and a decision tree to isolate their contribution.

\section{Implementation details}
\label{app:grid_selfcontained}

\paragraph{Recursive evaluation.}
The fixed-point interpretation of definite programs goes back to \citet{vanemden1976semantics}. Stratification permits a completed lower relation to be negated in a higher stratum \citep[Ch.~15]{abiteboul1995foundations}. In \Cref{prop:fixpoint}, observed edges can seed a relation that also has defining rules. The finite set of grades reachable on an input determines the bound on the number of rounds. We use G\"odel conjunction and disjunction for positive inference and the complement $1-v$ for a frozen negative literal.

\paragraph{Decision procedure.}
Write $D[r](a,c)$ for the depth record of the current witness. Positive observations start at zero, and absent edges start at infinity. Direct references inherit depth and converses transpose it. Let $J(a,c)$ be the set of active intermediate nodes attaining the maximum in \Cref{eq:godel_prod}. For a positive composition the depth is
\[
 d_{E_1\circ E_2}(a,c)=\min_{b\in J(a,c)}\{d_{E_1}(a,b)+d_{E_2}(b,c)\}.
\]
A rule adds one to the source depth. We prefer a higher degree, then a lower recorded depth, with witnesses scanned in increasing node order. The implementation waits for both degrees and depths to stabilize. The round bound in \Cref{prop:fixpoint} concerns degrees alone. The stored depth reflects the witnesses retained by the algorithm and need not minimize the length of every possible proof.

Among candidate relations, CLUTRR breaks degree and depth ties by training precision measured on the closed program before slot rewriting, then by ascending name. The GraphLog functions pass no precision prior, so tied degrees and depths go directly to the name comparison. Both systems therefore apply the same deterministic ranking on GraphLog. For cut-edge audits ($\mathrm{do}_{\rm obs}$), CLUTRR restricts evaluation to test graphs where both the evaluated model and the independent reference rules select the target label as their final prediction, whereas GraphLog (where multiple relations can hold simultaneously) samples graphs where both entail the recorded target with degree at least $1/2$.

\paragraph{Rule selection.}
The count-based gain in \Cref{eq:mdl_gain} trades off marginal coverage and the cost of writing a rule. In the text experiments $w_{\rm fp}=2.5$, $\lambda_{\rm form}=1.5$, $\lambda_{\rm lit}=0.25$, $p_{\min}=0.70$ and $s_{\min}=2$. An observed pair used by the filter has a recorded edge and is distinct from the query. For heads that also occur in the base vocabulary, we compute the fraction of such pairs on which a firing rule predicts a recorded relation of that type. We apply the filter only after five firings. The filtered variant uses a minimum fraction of 0.25. The default text configuration leaves the filter off.

\begin{algorithm*}[t]
\caption{Rule induction and the two uses of shared contexts}
\label{alg:graph_cortex}
\small
\begin{algorithmic}[1]
\STATE Input: training graphs with a query and answer per graph, base relations, target vocabulary, unary attributes, thresholds, mode and slot budget.
\STATE Mark the labelled pair positive for its answer and negative for other target relations. Retain any declared negative pairs. Build non-query observation masks.
\STATE On the two-hop subset when available, enumerate direct sources, converses and binary compositions. Include converses within compositions when enabled. Use endpoint attribute tests and irreflexivity as candidate guards.
\STATE For each target, repeatedly add a positive-gain rule meeting the support, marginal precision and optional observation thresholds. Maximize gain, then overall rule precision, fewer literals, total positive coverage and the serialized rule key, in that order.
\STATE Close the first-round program on all training graphs. Compute which positives and negatives are already covered.
\STATE Refit on residual coverage using pairs of base sources, a first-round head on either side of a base source, or two first-round heads. Keep the earlier rules.
\STATE Seed every learned head from its observed matrix when available and zero otherwise. Compute training precision after closure. Unobserved targets with no rules remain zero.
\IF{mode is factoring}
\STATE Collect sets of base relations filling the same operand position, and all pairs within each set. Simulate each proposed rewrite. Group by head, partner and guard, processing left operands before right operands and deduplicating between passes.
\STATE Score the reduction in rule count including the cost of defining the slot. Select the largest saving, preferring fewer members on ties. Commit the rewrite if the saving is positive and its form cost reaches the minimum (default 2.0). Repeat within the slot budget.
\ELSIF{mode is active transfer}
\STATE Count distinct shared contexts for each pair of unused base relations. The same rule can supply a key on each side. Select the pair with the most shared contexts, requiring at least two and breaking ties by ascending lexicographic order. Define its disjunctive slot and exclude both members from subsequent selection.
\STATE Iterate over targets in program order; for each target, process left operands before right operands, visit groups in first-seen order and deduplicate between passes. Rewrite complete groups. For each incomplete group, reject the missing branch if it directly covers a supervised negative; otherwise check affected training graphs under closure and reject any new false positive across all targets. Repeat within the slot budget.
\ENDIF
\STATE Return the resulting program. Directly observed symbols without defining rules remain immutable.
\end{algorithmic}
\end{algorithm*}

\paragraph{Factoring, active transfer and execution.}
A slot with members $A$ and $\kappa$ disjoint complete contexts saves $\lambda_{\rm form}[\kappa(|A|-1)-|A|]$ in form cost. Shared guards can also save literals. The implemented factoring score uses the actual net reduction in forms after deduplication. The threshold on distinct keys for active transfer is separate from this score.

For a proposed branch with guarded score $B_g$, a training graph $g$ is affected if some pair $(u,v)$ satisfies $B_g(u,v)\geq 1/2 > M_g[r](u,v)$, including unlabelled pairs. We reject any branch that directly covers a supervised negative. Otherwise, we recompute closure on the affected graphs and reject any new false positive across all targets. If no graph is affected, the local check suffices. Accepted extensions update the working program and the affected relation matrices before the next proposal.

For sparse sources we restrict composition to nonzero support. For Boolean matrices the product reduces to $\mathbf1[\sum_b M_1(a,b)M_2(b,c)>0]$. The implementation uses the max--min operation on graded inputs.

\paragraph{Grid semantics.}
The following definitions specify the grid program used in \Cref{sec:exp_fortress}.
\begin{itemize}[leftmargin=*,nosep]
  \item \textbf{Individuals and carrier primitives.} On an $S \times S$ grid ($P = S^2$), base measurements $\Mzero$ assign each cell $p$ a crisp or fuzzy membership in declared L0 predicates (\texttt{wall}, \texttt{beacon}, \texttt{watchtower}). Individuals of a concept are either the whole scene (\texttt{carrier}) or 8-connected components (\texttt{chain}). Domain-agnostic primitives between individuals $A$ and $B$ include 8-adjacent contact \texttt{touch}$(A,B)$, fuzzy inclusion \texttt{part}$(A,B) = |A \cap B| / |A|$, overlap \texttt{share}$(A,B)$ and 4-connected complement enclosure \texttt{enclosed}$(A,B)$ (every point of $A$ lies strictly inside a finite 4-connected component of the complement of $B$ unreachable from the grid border).
  \item \textbf{Product training and ordinal-sum readout.} A rule combines positive or negated literals $(u_1, \dots, u_k) \in [0,1]^k$, with existential quantifiers (\texttt{exists}, \texttt{exists2}) aggregated by $\max$ over individuals. During continuous parameter search, conjunction uses the smooth product $\prod_i u_i$, negation $1 - u$ and disjunction $1 - \prod_j (1 - v_j)$. At discrete readout, conjunction uses the two-piece ordinal sum $T_{\text{ord}}(u,v) = \frac{1}{2} + 2(u-\frac{1}{2})(v-\frac{1}{2})$ for $u,v \ge \frac{1}{2}$, $2uv$ for $u,v < \frac{1}{2}$ and $\min(u,v)$ otherwise, paired with $S_{\text{ord}}(u,v) = 1 - T_{\text{ord}}(1-u, 1-v)$, existential $\max$ and negation $1 - u$. Whenever operands entering negation avoid the boundary value $\frac{1}{2}$, every readout connective commutes with the $\frac{1}{2}$-cut. This holds automatically for Boolean-valued primitives such as \texttt{touch} and \texttt{enclosed}, though not for graded \texttt{part}$(A,B)$ at $\frac{1}{2}$. The main NL-Fortress program uses \texttt{touch} for the guard and \texttt{enclosed} for the beacon.
  \item \textbf{MDL rule selection and supervision.} Each anchor selects the identity criterion and conjunctive or disjunctive rule minimizing two-part MDL code length (data errors plus deduplicated literal and clause complexity). With automatic level placement, unplaced anchors are probed against frozen lower strata at each round and promoted in order of minimal MDL residual, discovering flat or multi-layer hierarchies without manual level assignments. In the main NL-Fortress benchmark, the learner receives spatial primitives, wall-component instance supervision, \texttt{guarded\_wall}, \texttt{beacon\_near\_wall} and the task label, while the enclosure concept label is withheld.
\end{itemize}

\section{Proofs and a counterexample}
\label{app:proofs}

\subsection{Convergence and thresholding (Proposition 1)}
\begin{proof}
\emph{Convergence.} Write $F_{\mathcal S_s}=F_s$, $T_{\mathcal S_s}=T_s$ and $G_{\mathcal S_s}=G_s$.
Let $\mathcal{S}_s$ be a recursive stratum over $P$ active nodes, and let $\mathcal{V}_s \subset [0,1]$ be the finite set of truth degrees present in the frozen lower-stratum matrices and initial values $M^{(0)}$ (together with $0, 1$, and $1-v$ for every lower-stratum negated literal value $v$). Because every rule body and relational constructor inside $\mathcal{S}_s$ uses solely $\min$ (G\"odel conjunction / product), $\max$ (G\"odel disjunction / witness existential), and permutation/transposition (\texttt{converse}), and forbids negation or non-monotone counts on symbols in $\mathcal{S}_s$, the immediate consequence operator $T_{\mathcal{S}_s}$ is:
(i) \emph{closed on $\mathcal{V}_s$}, since $\min$ and $\max$ return one of their arguments; and
(ii) \emph{monotone}, since each operation on a variable input is order preserving and all negations refer to frozen values. Taking the maximum with the previous state makes $T_{\mathcal S_s}$ inflationary.
Consider the finite lattice $\mathcal{L}_s = (\mathcal{V}_s)^{|\mathcal{S}_s| \times P^2}$ and its complete upper sublattice $\mathcal{L}_s^{\ge M^{(0)}} = \{X \in \mathcal{L}_s : X \ge M^{(0)}\}$. Each non-quiescent iteration strictly increases at least one of the $|\mathcal{S}_s| P^2$ scalar entries to a strictly larger element of $\mathcal{V}_s$. Since each entry can increase at most $|\mathcal{V}_s| - 1$ times, at most $|\mathcal{S}_s| P^2 (|\mathcal{V}_s| - 1)$ strict updates can occur before $M^{(t+1)} = M^{(t)}$, plus 1 final quiescence check, giving the upper bound $|\mathcal{S}_s| P^2 (|\mathcal{V}_s| - 1) + 1$ for convergence to some fixpoint $M^\star \in \mathcal{L}_s^{\ge M^{(0)}}$ of $T_{\mathcal{S}_s}$. To verify leastness, observe that for any $X \in \mathcal{L}_s$, $X$ is a fixpoint of $T_{\mathcal{S}_s}$ in $\mathcal{L}_s^{\ge M^{(0)}}$ iff $X \ge M^{(0)}$ and $X \ge F_{\mathcal{S}_s}(X)$, i.e., iff $X \ge G_{\mathcal{S}_s}(X) := \max(M^{(0)}, F_{\mathcal{S}_s}(X))$ (a pre-fixpoint of $G_{\mathcal{S}_s}$). For any such pre-fixpoint $Y \ge G_{\mathcal{S}_s}(Y)$, we have $M^{(0)} \le Y$, and inductively $M^{(t)} \le Y \implies M^{(t+1)} = T_{\mathcal{S}_s}(M^{(t)}) \le T_{\mathcal{S}_s}(Y) = Y$ by monotonicity of $T_{\mathcal{S}_s}$; hence $M^\star \le Y$. Because $M^\star \ge G_{\mathcal{S}_s}(M^\star)$ and $G_{\mathcal{S}_s}(M^\star) \ge G_{\mathcal{S}_s}(G_{\mathcal{S}_s}(M^\star))$ by monotonicity, applying the same bound to $Y = G_{\mathcal{S}_s}(M^\star)$ gives $M^\star \le G_{\mathcal{S}_s}(M^\star)$, so $M^\star = G_{\mathcal{S}_s}(M^\star)$ is the unique least fixpoint of $G_{\mathcal{S}_s}$ on $\mathcal{L}_s$ (and equivalently the unique least fixpoint of $T_{\mathcal{S}_s}$ on $\mathcal{L}_s^{\ge M^{(0)}}$).

\emph{Counterexample to Naive $P$-Round Bound (Odd Directed 5-Cycle).}
Consider $P{=}5$ nodes forming a directed 5-cycle $e = \{(i, (i{+}1)\bmod 5) : i \in \{0,\dots,4\}\}$ with coupled mutually recursive stratum rules $A \leftarrow e$, $B \leftarrow A \circ e$, and $A \leftarrow B \circ e$. Iteration 1 derives $A$ at path length 1; iteration 2 derives $B$ at length 2; iteration 3 derives $A$ at length 3; iteration 4 derives $B$ at length 4; iteration 5 derives $A$ at length 5 (self-loops); iteration 6 derives $B$ at length 6 (length-1 pairs); continuing until iteration 10 saturates both $A$ and $B$ on all $25$ pairs, strictly exceeding $P{=}5$ rounds.

\emph{Support and thresholding.}
We first establish the general support bound for arbitrary truth degrees $\alpha_i, \gamma_j \in [0,1]$ by structural induction on a finite derivation tree. A base leaf with observed or frozen degree $\alpha_i$ has support at least $\alpha_i$ in $M^{(0)}$ and hence in $M^\star \ge M^{(0)}$. At an inductive step applying a rule $(E,\mathcal{B})$ with guard degrees $\{\gamma_j\}$ via \Cref{eq:godel_prod,eq:godel_step}, direct references and converses preserve the lower bound, binary composition takes $\max$ over witnesses of $\min$ over its two sub-derivations (so the specific witness attains at least the minimum of its two child bounds), and intersecting with the guard set $\min_{\ell \in \mathcal{B}} \mu_\ell$ followed by taking $\max$ over rules preserves at least $\min(\min_i \alpha_i,\, \min_j \gamma_j)$. In particular, whenever all leaf degrees $\alpha_i \ge \frac{1}{2}$ and guard degrees $\gamma_j \ge \frac{1}{2}$, the derived degree satisfies $\mu^\star \ge \min(\min_i \alpha_i,\, \min_j \gamma_j) \ge \frac{1}{2}$ (strengthening to $\mu^\star \ge \min_i \alpha_i$ when the derivation is unguarded or all guards are crisp $\gamma_j = 1$). Moreover, for any $x, y \in [0,1]$, $\min(x,y) \ge \frac{1}{2} \iff (x \ge \frac{1}{2}) \land (y \ge \frac{1}{2})$ and $\max(x,y) \ge \frac{1}{2} \iff (x \ge \frac{1}{2}) \lor (y \ge \frac{1}{2})$. For any negated lower-stratum literal $\neg\ell$ with truth degree $v \in [0,1] \setminus \{\frac{1}{2}\}$, $1 - v \ge \frac{1}{2} \iff v \le \frac{1}{2} \iff v < \frac{1}{2} \iff \neg(v \ge \frac{1}{2})$ (excluding $v = \frac{1}{2}$ is necessary, since $1 - \frac{1}{2} = \frac{1}{2} \ge \frac{1}{2}$ whereas $\neg(\frac{1}{2} \ge \frac{1}{2}) = 0$). Hence thresholding at $\frac{1}{2}$ commutes identically with $T_{\mathcal{S}_s}$ at every iteration and at $M^\star$.
\end{proof}

\subsection{Preserving the original relations (Proposition 2)}
\begin{proof}
Suppose purely derived slot $S \in \mathcal{S}_s$ (initialized with $M^{(0)}[S] = \mathbf{0}$) is defined by the separate single-source rules $\{S \leftarrow a : a \in A\}$ for a finite relation subset $A \subseteq \bigcup_{j \le s} \mathcal{S}_j$ ($|A| \ge 2$), and a family of pairwise-disjoint complete matching rule groups $\{(t \leftarrow a \circ c, \mathcal{B}) : a \in A\}$ (each sharing identical head $t \in \mathcal{S}_s$, partner source expression $c$, guard body $\mathcal{B}$, and composition orientation) is rewritten into $(t \leftarrow S \circ c, \mathcal{B})$ (or the right-hand counterpart). By \Cref{prop:fixpoint}, the output of $\mathcal{P}$ (resp.\ $\mathcal{P}'$) on stratum $\mathcal{S}_s$ is the unique least fixpoint of $G_{\mathcal{S}_s}(X) = \max(M^{(0)}, F_{\mathcal{S}_s}(X))$ (resp.\ $G'_{\mathcal{S}_s}(X') = \max(M'^{(0)}, F'_{\mathcal{S}_s}(X'))$). At any fixpoint $M'$ of $G'_{\mathcal{S}_s}$, since $M'^{(0)}[S] = \mathbf{0}$, we have exact equality $M'[S](x,y) = \max(0, F'_{\mathcal{S}_s}(M')[S](x,y)) = \max_{a \in A} M'[a](x,y)$. Write $\mu_c^{M'}$ for the evaluation of source expression $c$ (including direct relations or converses) in $M'$. For any active witness $b$ ($m_b{=}1$), because G\"odel $\min$ distributes over finite $\max$:
\begin{align*}
  &\max_{b:m_b=1} \min\!\Big(\max_{a \in A} M'[a](u,b),\; \mu_c^{M'}(b,v)\Big) \\
  &= \max_{a \in A}\!\Big(\max_{b:m_b=1} \min(M'[a](u,b), \mu_c^{M'}(b,v))\Big).
\end{align*}
The symmetric identity holds for right-composition $c \circ S$, and any shared guard body $\mathcal{B}$ has a fixed degree $w = \mu_{\mathcal{B}}(u,v) \in [0,1]$ independent of $a \in A$, so $\min(\max_{a \in A} u_a, w) = \max_{a \in A} \min(u_a, w)$ commutes with finite $\max$ identically (even when $\mathcal{B}$ includes frozen lower-stratum negations). Consequently, for every original relation $r$, $F'_{\mathcal{S}_s}(M')[r] = F_{\mathcal{S}_s}(M'|_{\mathcal{P}})[r]$, so the map $M \mapsto (M, S{:=}\max_{a \in A} M[a])$ and restriction $M' \mapsto M'|_{\mathcal{P}}$ form an order-preserving bijection between the fixpoints of $G_{\mathcal{S}_s}$ and those of $G'_{\mathcal{S}_s}$. In particular, their unique least fixpoints above $M^{(0)}$ coincide entrywise on every original relation $r$.

After the left pass, the defining rules still enforce $M[S] = \max_{a \in A} M[a]$ at every fixed point. The right pass leaves these definitions unchanged. The same distributive identity therefore applies in both directions, so the two programs on the extended vocabulary have identical fixed points.
\end{proof}

\section{CLUTRR protocols and additional results}
\label{app:clutrr_full}

We use the \texttt{gen\_train23\_test2to10} split, with 9,074 training, 2,020 validation and 1,146 test examples. The learner uses the training answer but receives no intermediate proof. Using Python's random generator with seed 42, we sample 815 two-hop and 1,000 three-hop stories without replacement, processing hop counts in ascending order before shuffling the combined sample. We distinguish programs induced directly on extracted relations from the modular comparison in which we first learn the rules on gold graphs (\Cref{tab:grounding}). The text induction and scarcity experiments each allow up to four slots. The full gold-graph audit allows six and learns four. That audit uses pre-directed edges, no unary attributes, $p_{\min}=0.90$, $s_{\min}=2$, and $w_{\rm fp}=3.0$. In the scarcity experiments we enable gender guards and direct converses, but disable converses inside compositions. Here $p_{\min}=0.70$, $s_{\min}=2$ and $w_{\rm fp}=2.5$. For the text-only training sample, both 7B and 32B return valid JSON on all 1,815 training stories. On the test stories the corresponding rates are 99.39\% and 100\%.

\begin{table*}[!htbp]
\centering\small
\begin{tabular*}{\textwidth}{@{\extracolsep{\fill}}lrrr@{}}
\toprule
Method & All & 4--10 hops & 10 hops\\
\midrule
\multicolumn{4}{l}{\emph{Induction on 1,815 stories with coreference resolution}}\\
AMIE+ / FOIL, 7B & 25.04 / 31.68 & 22.63 / 29.81 & 17.65 / 18.49\\
\method{}, 7B, thresholded inputs & 36.56 & 34.30 & 28.57\\
\method{}, 7B, two slots & 38.05 & 35.69 & 28.57\\
\method{}, 32B, no converse inside compositions & 19.02 & 17.15 & 11.76\\
\method{}, 32B, thresholded inputs & 61.61 & 60.52 & 47.06\\
\method{}, 32B, four slots & 62.13 & 61.12 & 48.74\\
\midrule
\multicolumn{4}{l}{\emph{Fixed gold-trained core with 26 additional converse rules}}\\
3B / 7B & 23.47 / 43.37 & 21.83 / 41.08 & 14.29 / 33.61\\
32B & 65.01 & 63.61 & 47.90\\
\midrule
\multicolumn{4}{l}{\emph{Sentence-local 3B extraction without coreference}}\\
AMIE+ / FOIL & 7.5 / 16.2 & 6.8 / 13.5 & ---\\
R5 / \method{} & 18.1 / 17.0 & 14.6 / 14.0 & 8.7 / 6.7\\
R-GCN / Edge Transformer & 33.07 / 35.17 & 30.41 / 33.34 & 18.66 / 27.06\\
\bottomrule
\end{tabular*}
\caption{Additional CLUTRR comparisons with text at inference. Each block specifies where the rules came from. The 3B sentence-local run leaves 44.8\% of test chains disconnected.}
\label{tab:grounding}
\end{table*}

\paragraph{Compositional splits.}
We exclude a training graph if it contains the indicated edge type with a listed partner anywhere in the graph. The self-pair requires two instances. For \emph{mother}, the partners are father, mother, brother, sister, son and daughter. For \emph{sister}, they are father, mother, son, daughter, grandfather and grandmother. For \emph{son}, they are father, mother, husband, wife, grandfather and grandmother. We apply the corresponding condition to select affected test stories, and remove matching validation examples for neural model selection. The label on each split identifies an observed relation, not necessarily the answer to a query.

\begin{table*}[!htbp]
\centering\small
\begin{tabular*}{\textwidth}{@{\extracolsep{\fill}}lrrrrrrrrr@{}}
\toprule
Split & Train & Edge Trans. & R5 & AMIE+ & FOIL & DSR w/o LM & Flat & Active & Ten hops\\
\midrule
Mother & 7,225 & 46.08 & 74.04 & 55.93 & 55.93 & 64.71 & 76.07 & 97.11 & 95.8\\
Sister & 6,826 & 54.32 & 85.64 & 38.29 & 38.29 & 67.10 & 99.80 & 99.80 & 100.0\\
Son & 7,248 & 61.39 & 87.48 & 83.35 & 83.35 & 81.66 & 83.65 & 87.04 & 89.1\\
\bottomrule
\end{tabular*}
\caption{All OOD accuracy (\%) on all 1,003 long CLUTRR queries for each co-occurrence split. The targeted subsets are in \Cref{tab:slot_gen}. Neural baselines use five seeds; DSR w/o LM is a single run (seed 42, stochastic rule sampling) of our adaptation of \citet{zhang2023dsrlm} without its language model. The last column restricts Active to ten hops.}
\label{tab:holdout_full}
\end{table*}

\paragraph{Transfer on text-derived graphs.}
We apply the three holdouts to the 1,815-story sample with 7B and 32B readers. Each reader--holdout pair contributes one comparison per targeted test query (3,726 comparisons, with overlap across settings). Factoring alone preserves every candidate set and support degree across all 3,726 comparisons, yet changes 108 predictions purely through recorded derivation depth (21 errors corrected, 45 introduced, 42 wrong-to-wrong). Active retains every target covered by Flat and adds three on 32B \emph{sister} (449 versus 446 of 787), all answered correctly. Of the 139 prediction changes from Flat to Active, 136 have identical candidate labels, scores and training precisions, differing only in recorded depth (20 errors corrected, 57 introduced, 59 wrong-to-wrong). Across the six settings, Active scores 0.25--1.41 percentage points below Flat.

\paragraph{Ten-hop performance under data scarcity.}
The low-data experiments sample 181 or 453 training graphs without replacement using seeds 42--46. At 2\% of the training set (181 graphs) the mean ten-hop accuracy is 39.0\% for the flat learner and 60.2\% with active transfer, compared with 73.95 $\pm$ 10.99\% for adapted DSR without LM, 35.8\% for R5, 14.0\% for Edge Transformer, 4.5\% for AMIE+ and 6.1\% for FOIL. At 5\% (453 graphs), the corresponding scores are 99.0\%, 99.2\%, 75.80 $\pm$ 6.04\%, 78.3\%, 15.0\%, 37.3\% and 64.5\%. Training fractions refer to the number of graphs sampled. The co-occurrence experiments instead remove all graphs matching the specified condition.

\paragraph{DSR evaluation protocol.}
We adapted the public Scallop implementation of \citet{zhang2023dsrlm} (commit \texttt{5fda2c8}) to the same \texttt{gen\_train23\_test2to10} split used for \method{}. We ran Scallopy 0.1.9 on the CPU with automatic differentiation, using Python 3.10, PyTorch 2.8.0+cu128 and float32 rule probabilities. For every run we selected the earliest checkpoint with the highest development accuracy and evaluated it once on the test set.

\paragraph{Learning from text.}
The joint training script calls for a checkpoint and rule prior absent from the release. We initialized the reader from RoBERTa-base and generated the prior with a masked prediction for each of the 400 ordered pairs of relations. The highest-scoring token in the full vocabulary matched a relation name for 320 pairs. This procedure used no CLUTRR composition labels. We also corrected the batching code so that each entity pair receives the pooled representation of its own story.

We trained each model for 20 epochs with seed 42, batches of 16 and Adam, selecting on 2,020 short development stories. The encoder and extraction head used a learning rate of $10^{-5}$. Our joint models update the reader and rule weights simultaneously. \citet{zhang2023dsrlm} describe alternating updates and an additional loss on rules. The primary configuration (\texttt{text150}) used 150 candidate triples, a two-layer head and a rule learning rate of $0.01$. The second (\texttt{joint}) used 500 candidates, a four-layer head and a rule learning rate of $0.001$. The fixed model used the published 92 rules and a four-layer head.

All text models used an answer-level inverse loss with weight $0.1$ unless ablated. Both joint configurations retained the published rule validity filter. In the $2\times2$ comparison on 1,815 stories, we varied whether RoBERTa was fine-tuned and whether the inverse loss was active. The head remained trainable and the filter stayed in place. Removing the loss raised long-chain accuracy by 5.98 points with fine-tuning and 3.29 points with a frozen reader (\Cref{tab:dsr_text}).

\paragraph{Learning from gold graphs.}
DSR without LM receives the observed edges and the query. It learns a composition table from 8,000 candidate triples, each initialized with weight $0.1$. We sampled 100 triples per update (Adam, learning rate $0.01$, batch size 64). At inference we clipped weights to $[0,1]$ and used the 100 highest. We checked development accuracy every 100 updates. Starting at step 2,000, training stopped if the last 12 checks had yielded no improvement. We capped training at 16,000 updates or 1,000 epochs, whichever came first.

We used seed 42 for the full training set and each holdout, and seeds 42--46 for the 2\% and 5\% samples. The full and low-data runs used 2,020 development graphs. Applying each holdout to the development set left 1,612 graphs for \emph{mother}, 1,538 for \emph{sister} and 1,637 for \emph{son}.

\paragraph{Derivation coverage.}
When all scores are zero, argmax selects label 0. To distinguish missing derivations from zero scores, we independently computed Boolean closure over the positive-weight rules among the top 100. We kept the entity-inequality constraint, removed the iteration cap and asked whether any label was derivable for the query.

For \emph{mother}, \emph{sister} and \emph{son}, respectively, 289 of 495, 280 of 787 and 88 of 581 queries had all-zero scores. Of these, 286, 275 and 87 remained unreachable under Boolean closure. Argmax returned the correct label on 3, 24 and 3 all-zero queries. Counting every all-zero prediction as an error gives accuracies of 40.81\%, 58.83\% and 80.21\%. Among queries with a positive score, DSR answered 202 of 206, 463 of 507 and 466 of 493 correctly.

Each low-data condition yields 5,015 long-query evaluations across five seeds. From 2\% to 5\% training data, the fraction of all-zero predictions rose from 12.64\% (634/5,015) to 20.44\% (1,025/5,015). Accuracy on queries with positive scores also rose, from 87.81\% (3,847/4,381) to 94.96\% (3,789/3,990).

\paragraph{Published DSR results.}
\citet[Tables~6--7]{zhang2023dsrlm} report CLUTRR accuracies of $60.98\pm2.64$\% with learned rules and $61.34\pm1.56$\% with fixed rules. Our full-data runs score 31.94\% with 500 candidates and 52.71\% with fixed rules. On gold graphs at four to ten hops, their model with randomized initial weights scores 98.81\%, compared with 87.84\% for our uniformly initialized model. The main tables use the runs evaluated on our split.

\begin{table*}[!htbp]
\centering\small
\begin{tabular*}{\textwidth}{@{\extracolsep{\fill}}lrrrrr@{}}
\toprule
Method & Train & All & 2--3 hops & 4--10 hops & 10 hops\\
\midrule
\method{} (32B, frozen) & 1,815 & 62.13 & 69.23 & \textbf{61.12} & \textbf{48.74}\\
\method{} (32B, frozen + edge filter) & 1,815 & \textbf{62.65} & 73.43 & \textbf{61.12} & 47.06\\
\method{} (7B, frozen) & 1,815 & 38.05 & 54.55 & 35.69 & 28.57\\
\midrule
DSR-LM, 92 fixed rules & 1,815 & 46.95 & 66.43 & 44.17 & 34.45\\
DSR-LM, joint, 150 candidates & 1,815 & 20.16 & 46.15 & 16.45 & 21.01\\
DSR-LM, joint, 500 candidates & 1,815 & 20.24 & 46.85 & 16.45 & 14.29\\
DSR-LM, joint, 150 candidates, no inverse loss & 1,815 & 26.61 & 55.94 & 22.43 & 20.17\\
DSR-LM, joint, 150 candidates, frozen RoBERTa & 1,815 & 10.65 & 11.89 & 10.47 & 11.76\\
DSR-LM, joint, 150 candidates, frozen + no inverse loss & 1,815 & 15.18 & 25.17 & 13.76 & 11.76\\
\midrule
DSR-LM, 92 fixed rules & 9,074 & 52.71 & 90.21 & 47.36 & 32.77\\
DSR-LM, joint, 150 candidates & 9,074 & 19.46 & 51.05 & 14.96 & 9.24\\
DSR-LM, joint, 500 candidates & 9,074 & 31.94 & \textbf{90.91} & 23.53 & 22.69\\
\bottomrule
\end{tabular*}
\caption{Full raw-text comparison with our adaptation of DSR-LM \citep{zhang2023dsrlm} on CLUTRR (all 1,146 test queries: 143 at 2--3 hops, 1,003 at 4--10 hops, 119 at 10 hops; accuracy in percent). Every DSR-LM run uses seed 42, 20 epochs and 2,020-story dev selection; \method{} freezes Qwen2.5 without dev selection and was trained only on the 1,815-story slice.}
\label{tab:dsr_text}
\end{table*}

\paragraph{Reference interventions.}
For each slot we choose the group with greatest validation pair intersection over union. The groups are child, sibling, spouse and parent. A test story counts once per slot if the original decision is correct. We check whether the reference closure contains a member of the aligned group on any ordered pair other than the query pair. We count a flip when clamping the slot lowers support for the correct target below $1/2$. This measures loss of support, independent of the tie-breaker. The edge audit deletes facts from gold graphs and recomputes both the reference and learned closures.

\begin{table*}[!htbp]
\centering
\small
\setlength{\tabcolsep}{2.9pt}\resizebox{\textwidth}{!}{%
\begin{tabular}{llccccr}
\toprule
Method & Input & All & 2--3 hops & 4--10 hops & 10 hops & TFLOPs \\
\midrule
Qwen 3B & NL / triples & 29.49 / 25.48 & 21.68 / 20.98 & 30.61 / 26.12 & 33.61 / 30.25 & 1.17 / 1.04 \\
Qwen 7B & NL / triples & 29.58 / 32.72 & 31.47 / 23.08 & 29.31 / 34.10 & 24.37 / 36.13 & 3.68 / 3.35 \\
Qwen 32B & NL / triples & 50.17 / 45.72 & 55.94 / 34.97 & 49.35 / 47.26 & 33.61 / 41.18 & 20.16 / 16.70 \\
R1-Distill 32B & NL / triples & 59.42 / 55.41 & 60.84 / 51.05 & 59.22 / 56.03 & 35.29 / 45.38 & 100.74 / 93.39 \\
\midrule
NeuralLP & Gold-L0 & 34.40 $\pm$ 0.30 & 72.73 $\pm$ 0.00 & 28.93 $\pm$ 0.34 & 26.89 $\pm$ 0.84 & $<0.001$ \\
R-GCN & Gold-L0 & 58.45 $\pm$ 2.21 & 96.50 $\pm$ 0.00 & 53.02 $\pm$ 2.52 & 38.83 $\pm$ 2.10 & $<0.001$ \\
Edge Transformer & Gold-L0 & 69.23 $\pm$ 4.13 & 93.70 $\pm$ 6.25 & 65.74 $\pm$ 4.00 & 46.89 $\pm$ 4.62 & $<0.001$ \\
NCRL & Gold-L0 & 83.87 $\pm$ 6.29 & 93.01 $\pm$ 6.05 & 82.57 $\pm$ 7.35 & 72.94 $\pm$ 13.27 & $<0.001$ \\
CTP & Gold-L0 & 87.80 $\pm$ 2.87 & 93.01 $\pm$ 6.05 & 87.06 $\pm$ 3.76 & 73.44 $\pm$ 7.81 & $<0.001$ \\
DSR w/o LM (our adaptation) & Gold-L0 & 88.92 & 96.50 & 87.84 & 89.08 & --- \\
R5 & Gold-L0 & 93.49 $\pm$ 1.09 & 94.40 $\pm$ 4.69 & 93.36 $\pm$ 0.83 & 90.26 $\pm$ 0.96 & $<0.001$ \\
AMIE+ (190 rules) & Gold-L0 & 99.39 & 96.50 & 99.80 & 100.00 & $<0.001$ \\
FOIL (62 rules) & Gold-L0 & 99.39 & 96.50 & 99.80 & 100.00 & $<0.001$ \\
\midrule
\method{} (42 rules, 4 slots) & \textbf{Gold-L0} & \textbf{99.39}$^\dagger$ & \textbf{96.50} & \textbf{99.80} & \textbf{100.00} & $<0.001$ \\
Reference rules & Gold-L0 & \emph{99.39}$^\dagger$ & \emph{96.50} & \emph{99.80} & \emph{100.00} & --- \\
\bottomrule
\end{tabular}%
}
\vspace{2pt}
\begin{flushleft}
\footnotesize
$^\dagger$Strict unique accuracy (zero tie-breaking) is identically 98.08\% for both \method{} and the reference rules (conflict rate 1.92\%, abstain rate 0.00\%); off-path entailment precision at $k{=}3$ is 100.00\% ($846/846$, 0 conflicts). Restricted strictly to non-truncated completions ($1{,}017/1{,}146$ NL and $1{,}008/1{,}146$ Triples), DeepSeek-R1-Distill-32B reaches 66.96\% / 63.00\% overall and 55.26\% ($42/76$) / 58.06\% ($54/93$) at $k{=}10$.
\end{flushleft}
\caption{CLUTRR on gold graphs, and prompted models with text or triples. Neural graph baselines give means and standard deviations over five seeds; AMIE+, FOIL and \method{} are deterministic, while DSR w/o LM (our adaptation) uses stochastic rule sampling in a single full-data run (seed 42). Bold highlights \method{}. Accuracy is in percent. The last column reports estimated TFLOPs per query with prefix caching for the language models.}
\label{tab:clutrr_main}
\end{table*}

\begin{table*}[!htbp]
\centering
\small
\setlength{\tabcolsep}{2.9pt}\resizebox{\textwidth}{!}{%
\begin{tabular}{llccccc}
\toprule
Slot & Members & Group & IoU & Form cost saved & With: flip ($n$) & Without: flip ($n$) \\
\midrule
\texttt{rel\_slot\_0} & $\{\texttt{daughter}, \texttt{son}\}$ & \texttt{child} & 1.000 & $+9.0$ & 76.15\% (1,061) & \textbf{0.00\%} (78) \\
\texttt{rel\_slot\_1} & $\{\texttt{brother}, \texttt{sister}\}$ & \texttt{sibling} & 1.000 & $+9.0$ & 63.63\% (1,064) & \textbf{0.00\%} (75) \\
\texttt{rel\_slot\_2} & $\{\texttt{husband}, \texttt{wife}\}$ & \texttt{spouse} & 1.000 & $+6.0$ & 84.21\% (323) & \textbf{0.00\%} (816) \\
\texttt{rel\_slot\_3} & $\{\texttt{father}, \texttt{mother}\}$ & \texttt{parent} & 1.000 & $+6.0$ & 83.00\% (841) & \textbf{0.00\%} (298) \\
\midrule
\multicolumn{7}{l}{Edge agreement on cuts: 5,809/5,809. On non-cuts: 1,299/1,299 across 377 graphs.}\\
\bottomrule
\end{tabular}%
}
\caption{Concepts learned from gold graphs. Form cost is measured with $\lambda_{\rm form}=1.5$ per rule (20 net rules saved across the four slots). The two rightmost columns separate stories with and without a matching non-query pair in the reference closure. Counts refer to slot--story pairs.}
\label{tab:clutrr_audits}
\end{table*}

\begin{table*}[!htbp]
\centering
\small
\setlength{\tabcolsep}{2.9pt}\resizebox{\textwidth}{!}{%
\begin{tabular}{lcccc}
\toprule
\textbf{Method} & \textbf{Rules} & \textbf{Overall / OOD} & \textbf{3-Hop Targets} & \textbf{$\mathrm{do}_{\rm obs}$ (Cut/NC)} \\
\midrule
\multicolumn{5}{l}{\emph{A. CLUTRR with six derived targets held out at two hops}}\\
\method{} ($R{=}1$, $k{=}2$ / all $k{=}2,3$) & 52 & 70.33 / 66.60\% & 0.00\% (OOD: 0.00\%) & 100.0 / 100.0\% \\
2-hop FOIL / AMIE+ (all $k{=}2,3$) & 52 / 164 & 70.33 / 66.60\% & 0.00\% (OOD: 0.00\%) & 100.0 / 100.0\% \\
\textbf{\method{} ($R{=}2$, no slots)} & 61 & \textbf{99.21 / 99.60\%} & \textbf{97.35\% (OOD: 98.81\%)} & \textbf{100.0 / 100.0\%} \\
\textbf{\method{} ($R{=}2$, +4 slots)} & \textbf{42} & 99.04 / 99.40\% & \textbf{97.65\% (OOD: 99.10\%)} & \textbf{100.0 / 100.0\%} \\
\midrule
\multicolumn{5}{l}{\emph{B. MultiGen-3Hop, 600 test graphs}}\\
\method{} ($R{=}1$, $k{=}2$ / all $k{=}2,3$) & 4 & 50.00\% (L1: 100\%) & 0.00\% & 40.0 / 49.1\% \\
2-hop FOIL / AMIE+ (all $k{=}2,3$) & 4 / 4 & 50.00\% (L1: 100\%) & 0.00\% & 40.0 / 49.1\% \\
\textbf{\method{} ($R{=}2$, no slots)} & \textbf{8} & \textbf{100.00\%} (L1: 100\%) & \textbf{100.00\%} & \textbf{100.0 / 100.0\%} \\
\bottomrule
\end{tabular}%
}
\caption{Second-round induction with binary compositions. In Suite A, six relations (niece, nephew and four in-law relations) are training targets only at three hops. Suite B uses six base relations, four two-hop concepts and four three-hop targets. Adding four slots to Suite A preserves relation matrices but changes some depth-based tie-breaks. Both two-round variants abstain on two of 340 held-class queries and score 100\% at ten hops.}
\label{tab:r2_non2hop}
\end{table*}

\begin{table*}[!htbp]
\centering
\small
\setlength{\tabcolsep}{2.9pt}\resizebox{\textwidth}{!}{%
\begin{tabular}{llcccc}
\toprule
\textbf{Soft-L0 Source} & \textbf{t-Norm} & \textbf{Overall} & \textbf{$k{=}10$ Acc} & \textbf{$k{=}10$ $\bar{\mu}$} & \textbf{Frac.$<$0.5} \\
\midrule
3B (triple) & G\"odel / Prod & 23.47\% / 23.47\% & \textbf{14.29\%} / 12.61\% & \textbf{0.900} / 0.762 & \textbf{0.0\%} / 2.6\% \\
3B (relation) & G\"odel / Prod & \textbf{23.21\%} / 22.34\% & \textbf{13.45\%} / 11.76\% & \textbf{0.770} / 0.682 & \textbf{7.9\%} / 23.7\% \\
7B (triple) & G\"odel / Prod & \textbf{43.37\%} / 42.58\% & 33.61\% / 33.61\% & \textbf{0.925} / 0.841 & \textbf{0.0\%} / 1.6\% \\
7B (relation) & G\"odel / Prod & \textbf{41.88\%} / 41.62\% & 33.61\% / 33.61\% & \textbf{0.811} / 0.754 & \textbf{3.2\%} / 14.3\% \\
32B (triple) & G\"odel / Prod & 65.01\% / 65.01\% & 47.90\% / 47.90\% & \textbf{0.978} / 0.965 & 0.0\% / 0.0\% \\
32B (relation) & G\"odel / Prod & 64.75\% / \textbf{65.01\%} & 46.22\% / 46.22\% & \textbf{0.961} / 0.956 & 1.6\% / 1.6\% \\
\bottomrule
\end{tabular}%
}
\caption{Minimum and product conjunction on the same extracted graphs, using triple or relation-token confidence. The last two columns use ten-hop queries with a positive maximum target degree and give its mean and the fraction below $1/2$.}
\label{tab:godel_vs_prod}
\end{table*}

\Needspace{14\baselineskip}
\section{GraphLog and NL-Fortress}
\label{app:h2_diag}

For GraphLog v1.1, the five worlds are training worlds 0 and 1 and test worlds 54, 55 and 56. We resplit each world by length. Short questions are split 85/15 for training and validation using seeds 42--46. All four- and five-hop questions are used for evaluation. Deterministic symbolic learners average over these five short-chain splits, whereas the four neural baselines average over five training seeds (42--46) on split 42. The single recorded label need not capture the full reference set. For each query $q$, let $P_q$ and $R_q$ denote the predicted and reference relation sets at threshold $1/2$. Within each world, we compute set $F_1$ as $2\sum_q |P_q\cap R_q|/\sum_q(|P_q|+|R_q|)$. We then report macro-averages over worlds, followed by means and standard deviations across runs. For single-answer membership in the reference set, 79.73\% of Edge Transformer's predictions and 74.23\% of FOIL's belong to that set. AMIE+~(PCA) yields eligible interventions in only 18 of 25 world--split combinations (4, 3, 4, 3 and 4 worlds across splits 42--46). Averaging over eligible worlds within each split and then equally across splits gives 14.44\% for Cut and 98.23\% for Keep; \Cref{tab:graphlog_main} therefore leaves its intervention entries blank.

\begin{table*}[!htbp]
\centering
\small
\setlength{\tabcolsep}{2.9pt}\resizebox{\textwidth}{!}{%
\begin{tabular}{lccccccc}
\toprule
World & Queries & Ref. & Accuracy & Recall & Set F1 & Slots & Cut / keep\\
\midrule
\texttt{rule\_0} & 2,244 & 55.61 & \textbf{53.70} & 96.17 & 63.92 & 1 & 22.0 / 100.0 \\
\texttt{rule\_1} & 2,101 & 51.78 & \textbf{40.60} & 88.96 & 70.37 & 1 & 82.0 / 100.0 \\
\texttt{rule\_54} & 1,147 & 79.08 & \textbf{72.71} & 82.39 & 46.19 & 0 & 42.0 / 98.0 \\
\texttt{rule\_55} & 1,217 & 71.73 & \textbf{67.05} & 90.47 & 45.63 & 0 & 44.0 / 100.0 \\
\texttt{rule\_56} & 717 & 67.50 & \textbf{64.02} & 94.84 & 67.80 & 0 & 42.0 / 100.0 \\
\midrule
\textbf{Macro (42)} & \textbf{7,426} & \textbf{65.14} & \textbf{59.62} & \textbf{90.57} & \textbf{58.78} & \textbf{2/5} & \textbf{46.4 / 99.6} \\
\textbf{Primary} & \textbf{7,426} & \textbf{65.14} & \textbf{59.22 $\pm$ 0.43} & \textbf{91.85 $\pm$ 1.01} & \textbf{58.48 $\pm$ 1.05} & \textbf{5/5} & \textbf{36.1 $\pm$ 6.8 / 99.8 $\pm$ 0.2} \\
\textbf{Control} & 7,426 & 65.14 & 57.63 $\pm$ 1.21 & 94.61 $\pm$ 0.23 & 59.16 $\pm$ 1.14 & 5/5 & 26.7 $\pm$ 2.0 / 99.8 $\pm$ 0.2 \\
\textbf{Filtered} & 7,426 & 65.14 & \textbf{60.72 $\pm$ 0.92} & 81.79 $\pm$ 2.02 & 52.11 $\pm$ 1.56 & 0/5 & 29.8 $\pm$ 4.0 / 99.8 $\pm$ 0.4 \\
\bottomrule
\end{tabular}%
}
\caption{GraphLog scores (\%) by world (seed 42) and across seeds. The primary fit uses minimum support 3 and rule cost 2.0. The last two rows fix these at 2 and 1.5. Slots count worlds for individual runs and seeds with at least one slot for aggregates.}
\label{tab:graphlog_perworld}
\end{table*}

\begin{figure*}[!htbp]
\centering
\includegraphics[width=.78\textwidth]{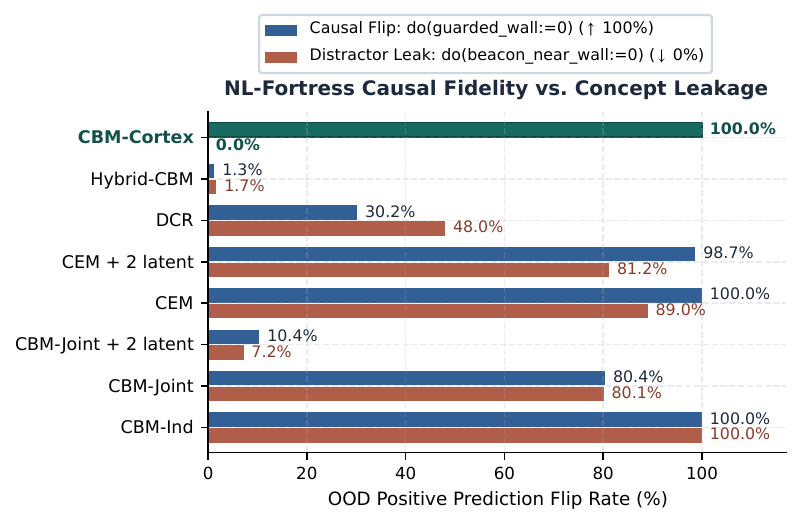}
\caption{NL-Fortress interventions on initially positive predictions (neural baselines average five seeds). The learned conjunction requires a guarded wall and ignores beacon proximity. A large distractor effect and a small response to disabling the guard indicate different failures.}
\label{fig:fortress_causal}
\end{figure*}

\paragraph{Causal intervention and runtime.}
The grid program requires both an enclosed beacon and a guarded wall. The required-concept edit disables the latter in the baseline comparison in \Cref{fig:fortress_causal}. Across eight H20 shards, the slowest shard for the 300 colloquial descriptions took 50.24\,s for the 3B extractor, 223.12\,s for Qwen2.5-32B chain of thought, 574.21\,s for PAL and 3,355.81\,s for R1. The text experiments in \Cref{tab:clutrr_slm} concern a different workload.

\paragraph{Two rings in the same scene.}
NL-Fortress-H2 contains 240 training, 80 validation and 200 OOD scenes, each with two wall rings, two watchtowers and 13 sentences. In this diagnostic, the learner receives ground-truth grids and supervision for enclosure and wall guarding. The learner recovered the rule for an enclosed beacon. It achieved 80.00\% OOD accuracy on \texttt{bound\_sanctuary}, including 90.00\% on negatives where the two conditions hold on separate structures. The learned rule combines enclosure with beacon--watchtower proximity. Disabling enclosure reversed all 76 positive predictions. Disabling the guard reversed none. A whole-scene guard label was positive in 90\% of training scenes and the selected rule was constant true. Counting two distinct guarded rings requires retaining the identity of each ring. Two whole-scene truth values lose that information.

\begin{table*}[!htbp]
\centering
\small
\setlength{\tabcolsep}{2.9pt}\resizebox{\textwidth}{!}{%
\begin{tabular}{llccccc}
\toprule
Method & Input & Clean & Colloquial & Flip & Leak & TFLOPs\\
\midrule
Qwen 3B & NL CoT & 50.00 & --- & --- & --- & 3.96 \\
Qwen 7B & NL CoT & 52.67 & --- & --- & --- & 9.59 \\
Qwen 32B & NL CoT & 66.67 & 63.67 & --- & --- & 43.26 / 46.92 \\
Qwen 32B & Map CoT & 56.67 & --- & --- & --- & 53.70 \\
Qwen 32B + Python PAL & Code Interpreter & 49.00$^*$ & 63.33$^*$ & --- & --- & 61.75 / 67.80 \\
R1-Distill 32B & NL CoT$^\dagger$ & 83.33 & 84.67 & --- & --- & 194.46 / 197.09 \\
R1-Distill 32B & Map CoT$^\dagger$ & 69.00 & --- & --- & --- & 182.35 \\
\midrule
MLP & 3B grid & 50.00 $\pm$ 2.19 & --- & --- & --- & 3.29 \\
2D-CNN & 3B grid & 62.07 $\pm$ 4.11 & --- & --- & --- & 3.29 \\
CBM-Ind & 3B grid & 56.27 $\pm$ 1.44 & --- & 100.0 & 100.0 & 3.29 \\
CBM-Joint & 3B grid & 57.33 $\pm$ 2.20 & --- & 80.4 $\pm$ 39.3 & 80.1 $\pm$ 39.9 & 3.29 \\
Joint + 2 latent & 3B grid & 61.20 $\pm$ 3.73 & --- & 10.4 $\pm$ 10.4 & 7.2 $\pm$ 9.2 & 3.29 \\
DCR & 3B grid & 55.73 $\pm$ 4.66 & --- & 30.2 $\pm$ 36.7 & 48.0 $\pm$ 34.7 & 3.29 \\
CEM & 3B grid & 60.93 $\pm$ 3.45 & --- & 100.0 & 89.0 $\pm$ 22.1 & 3.29 \\
CEM + 2 latent & 3B grid & 63.40 $\pm$ 3.35 & --- & 98.7 $\pm$ 1.9 & 81.2 $\pm$ 21.0 & 3.29 \\
Hybrid-CBM & 3B grid & 66.60 $\pm$ 1.50 & --- & 1.3 $\pm$ 1.2 & 1.7 $\pm$ 2.0 & 3.29 \\
\midrule
\multicolumn{7}{l}{\emph{Controls given the same spatial primitives (contact and enclosure)}}\\
LogReg / Tree & 3B primitives & 100.00 & 100.00 & 100.0 & 0.0 & 3.29 \\
\midrule
\method{} & \textbf{3B grid} & \textbf{100.00} & \textbf{100.00} & \textbf{100.0} & \textbf{0.0} & \textbf{3.29 / 3.82} \\
\method{} & \textbf{7B grid} & \textbf{100.00} & \textbf{97.67} & 100.0$^\ddagger$ & 0.0$^\ddagger$ & \textbf{8.12 / 9.42} \\
\bottomrule
\end{tabular}%
}
\vspace{2pt}
\begin{flushleft}
\footnotesize
$^*$On the clean split, 109 of 300 generated scripts raised an exception. On the colloquial split, 33 crashed or omitted the code block.\\
$^\dagger$DeepSeek-R1-Distill-32B reached the 4,096-token limit on 39/300 (13.0\%, Clean NL), 32/300 (10.7\%, Clean Map), and 25/300 (8.3\%, Colloquial NL) scenes (mean 2,399--2,754 output tokens); restricted to non-truncated completions, accuracy is 95.79\% ($250/261$, Clean NL), 92.36\% ($254/275$, Colloquial NL), and 77.24\% ($207/268$) on the exact ASCII map.\\
$^\ddagger$For 7B, the two intervention entries follow analytically from the frozen conjunction on positive predictions. The intervention experiment used the 3B grids ($n=150$).
\end{flushleft}
\caption{NL-Fortress scores (\%). Zero standard deviations are omitted. Neural concept baselines share the 3B grids and use five seeds; the primitive controls also use five seeds. Flip and leak refer to setting \texttt{guarded\_wall} and \texttt{beacon\_near\_wall} to zero, respectively, conditional on an initially positive prediction. The 3B core has 150 such cases. The last column reports nominal prefix-cached TFLOPs per scene.}
\label{tab:fortress_full}
\end{table*}

\clearpage
\section{Inference cost, extraction and sensitivity}
\label{app:provenance}

\paragraph{Symmetric FLOP accounting.}
For any Transformer with $N_{\text{params}}$ parameters, we compute nominal inference FLOPs per query as $2 N_{\text{params}} T_{\text{total}}$, reporting both:
\begin{itemize}[leftmargin=*,nosep]
  \item \textbf{Uncached TFLOPs:} $T_{\text{total}} = T_{\text{in}} + T_{\text{out}}$ summed across all calls per scene/story;
  \item \textbf{Symmetric prefix KV-cached TFLOPs:} $T_{\text{total}} = (T_{\text{in}} - T_{\text{shared}}) + T_{\text{out}}$, where $T_{\text{shared}}$ is computed strictly as the longest common token prefix across two disjoint probe user messages (\texttt{"Alpha"} vs.\ \texttt{"99999"}) with \texttt{add\_special\_tokens=False} (excluding non-cacheable post-user assistant turn tokens), and $T_{\text{out}}$ counts tokens up to the first stop token in the union of tokenizer and generation-config EOS IDs.
\end{itemize}
The grid extractor repeats a long demonstration prefix for each sentence. Reusing it has a larger effect there than on a single-call baseline. For instance, 7B colloquial extraction costs an estimated 103.90 TFLOPs without caching and 9.42 with caching. These nominal estimates exclude rule induction, symbolic execution and cache management.

\begin{table*}[!htbp]
\centering
\small
\setlength{\tabcolsep}{2.9pt}\resizebox{\textwidth}{!}{%
\begin{tabular}{llccc}
\toprule
Split & Model or extractor & Uncached & Cached & Ratio\\
\midrule
CLUTRR & Qwen 3B (text / triples) & 2.79 / 2.76 & 1.17 / 1.04 & $2.38\times$ / $2.66\times$ \\
CLUTRR & Qwen 7B (text / triples) & 7.67 / 7.60 & 3.68 / 3.35 & $2.08\times$ / $2.27\times$ \\
CLUTRR & Qwen 32B (text / triples) & 37.33 / 34.99 & 20.16 / 16.70 & $1.85\times$ / $2.09\times$ \\
CLUTRR & R1 (text / triples) & 117.18 / 110.96 & 100.74 / 93.39 & $1.16\times$ / $1.19\times$ \\
CLUTRR & Local (3B / 7B) & 4.44 / 11.07 & 1.63 / 4.12 & $2.73\times$ / $2.68\times$ \\
CLUTRR & Story (3B / 7B / 32B) & \textbf{5.62 / 13.70 / 59.97} & \textbf{1.70 / 4.03 / 18.36} & $3.31\times$ / $3.40\times$ / $3.27\times$ \\
\midrule
Clean & Qwen 3B & 5.28 & 3.96 & $1.34\times$ \\
Clean & Qwen 7B & 12.86 & 9.59 & $1.34\times$ \\
Clean & Qwen 32B (text / map) & 57.35 / 67.79 & 43.26 / 53.70 & $1.33\times$ / $1.26\times$ \\
Clean & Qwen 32B + PAL & 78.13 & 61.75 & $1.27\times$ \\
Clean & R1 (text / map) & 210.91 / 198.80 & 194.46 / 182.35 & $1.08\times$ / $1.09\times$ \\
Clean & Grid (3B / 7B) & \textbf{28.97 / 71.50} & \textbf{3.29 / 8.12} & $8.81\times$ / $8.81\times$ \\
\midrule
Colloquial & Qwen 32B & 63.76 & 46.92 & $1.36\times$ \\
Colloquial & Qwen 32B + PAL & 84.19 & 67.80 & $1.24\times$ \\
Colloquial & R1 & 213.54 & 197.09 & $1.08\times$ \\
Colloquial & Grid (3B / 7B) & \textbf{42.10 / 103.90} & \textbf{3.82 / 9.42} & $11.03\times$ / $11.04\times$ \\
\bottomrule
\end{tabular}%
}
\caption{Estimated language model inference cost in TFLOPs per query (1,146 CLUTRR questions or 300 scenes per NL-Fortress condition). The ratio divides uncached by prefix-cached cost. Paired inputs follow the order indicated in parentheses. R1 denotes DeepSeek-R1-Distill-Qwen-32B.}
\label{tab:compute_full}
\end{table*}

\paragraph{Input to the language model.}
The prompts specify which information may enter the program. The extractor never receives the target relation.
\begin{itemize}[leftmargin=*,nosep]
  \item \textbf{Sentence-local extraction.} The prompt requests direct family relations and any gender information evident from names, pronouns or relation words. It prohibits multi-hop inference and cross-sentence chaining. The relation vocabulary comprises aunt, brother, daughter, father, granddaughter, grandfather, grandmother, grandson, husband, mother, sister, son, uncle and wife. The JSON contains a list of triples and a gender map (male, female or unknown). Two invented examples demonstrate the output format.
  \item \textbf{Story-level coreference.} The extractor receives a list of people and the complete story. It may resolve pronouns across sentences. We ask it to report every direct relation, without chaining relations. Its only outputs are directed triples and attributes. The prompt illustrates direction, including the use of both directions for a symmetric observation. For a triple with generated tokens $T$ we use $\alpha=\exp(\sum_{t\in T}\log p_t/|T|)$ under greedy decoding. We also evaluate confidence computed from relation tokens alone.
  \item \textbf{Spatial extraction.} Given one sentence at a time, the grid extractor returns wall, beacon or watchtower cells, or an empty observation for irrelevant material. The examples use clean wording. For colloquial inputs the extractor and the prompted baselines receive the same generic note on phrasing. No topological predicate occurs in the extraction prompt.
\end{itemize}

\paragraph{Dataset provenance (SHA-256).}
All public benchmark files are fingerprinted prior to execution:
\begin{itemize}[leftmargin=*,nosep]
  \item \textbf{CLUTRR \texttt{gen\_train23\_test2to10}:}
  \texttt{train.csv}: \texttt{38963d01a20789ac\allowbreak dd38bc4a338f5907\allowbreak 0457928072f01865\allowbreak 7c9cb59e6d7447de};
  \texttt{validation.csv}: \texttt{418d712579e6c9bb\allowbreak 3f0e835cb0971372\allowbreak c06bc7816ea97c5e\allowbreak 2ac5f24d9b896e51};
  \texttt{test.csv}: \texttt{d49c7cbe4f575b48\allowbreak b279313e706ef43e\allowbreak 127bfa85b0e860db\allowbreak 94fdeb617aea07e9}.
  \item \textbf{GraphLog v1.1 (5-world pack):} \texttt{5afa9b74b52a5671\allowbreak 7b370fbee57a9b0d\allowbreak f948e4c44c6fb187\allowbreak 1a52343b589ad711}.
  \item \textbf{NL-Fortress v1 Clean OOD ($N{=}300$):} \texttt{21c7d0ca735a0ea0\allowbreak 64b79cc7b78a4809\allowbreak c74b635316bd052d\allowbreak f1ebc325af5be311}.
  \item \textbf{NL-Fortress Colloquial OOD ($N{=}300$, pixel-identical to the clean ground-truth grids):} \texttt{ffc06ca0e44c3790\allowbreak 1c78c27a388a28b8\allowbreak 58b3fe28c10e64ce\allowbreak 02970a3442d345aa}.
\end{itemize}

\paragraph{Sensitivity to rule selection.}
\Cref{tab:ablation_sensitivity} varies the number of rounds, marginal precision, false-positive weight and threshold for consistency with observed edges.

\begin{table*}[!htbp]
\centering
\small
\setlength{\tabcolsep}{2.9pt}\resizebox{\textwidth}{!}{%
\begin{tabular}{llccccc}
\toprule
Benchmark & $(R,p_{\min},w_{\rm fp},\mathrm{obs})$ & Rules & OOD & Other & Set F1 & Cut / keep\\
\midrule
CLUTRR & $R{=}1,\; p_{\min}{=}0.70,\; w_{\mathrm{fp}}{=}2.5$ & 42 (4) & 99.80\% & $k{=}10$: 100.00\% & --- & 100.0\% / 100.0\% \\
CLUTRR & $R{=}2$, five configurations & 42 (4) & 99.80\% & $k{=}10$: 100.00\% & --- & 100.0\% / 100.0\%\\
\midrule
GraphLog & $(1, 0.55, 1.5, 0.0)$ & 52.4 & 58.45\% & Hit: 75.11\% & 57.99\% & 26.4\% / 99.6\% \\
GraphLog & $(1, 0.55, 1.5, 0.25)$ & \textbf{36.6} & \textbf{59.81\%} & Hit: 71.93\% & 49.19\% & \textbf{33.2\%} / 100.0\% \\
GraphLog & $(2, 0.55, 1.5, 0.0)$ & 53.4 & 57.93\% & Hit: 75.01\% & 58.05\% & 23.6\% / 99.6\% \\
GraphLog & $(2, 0.55, 1.5, 0.25)$ & \textbf{37.6} & \textbf{60.05\%} & Hit: 72.38\% & 49.36\% & \textbf{33.6\%} / 100.0\% \\
GraphLog & $(2, 0.70, 1.5, 0.0)$ & 52.2 & 56.78\% & Hit: 74.36\% & 56.62\% & 23.2\% / 99.6\% \\
GraphLog & $(2, 0.70, 1.5, 0.25)$ & \textbf{35.2} & \textbf{58.09\%} & Hit: 68.94\% & 47.68\% & \textbf{33.2\%} / 98.8\% \\
\bottomrule
\end{tabular}%
}
\caption{Sensitivity to training choices. Hit is agreement with any relation in the reference set. GraphLog rows use seed 42. The two-round gold CLUTRR fits vary $p_{\min}$ over 0.55, 0.70 and 0.85 at $w_{\rm fp}=2.5$, then use $w_{\rm fp}=1.5$ or 4 at $p_{\min}=0.70$; all six CLUTRR configurations recover the same 42-rule program and therefore share the intervention results of the full-data audit. On GraphLog ($s_{\min}{=}2$, $\lambda_{\text{form}}{=}1.5$, minimum five observed firings), setting the edge-filter threshold to 0.25 consistently cuts rules by $\sim$30\% while lifting OOD accuracy and cut agreement.}
\label{tab:ablation_sensitivity}
\end{table*}

\end{document}